\documentclass[letterpaper]{article}
\usepackage{aaai2027}
\usepackage[hyphens]{url}
\usepackage{graphicx}
\usepackage{natbib}
\usepackage{caption}
\usepackage{algorithm,algorithmic}
\usepackage{amsmath,amsfonts,booktabs,multirow}
\usepackage[table]{xcolor}
\title{ADAPT: Adaptive Discrepancy Alignment for Pretraining-Free Test-Time Low-Dose CT Restoration}
\author{Jaehyun Cho\textsuperscript{\rm 1}, Hyensoo Jang\textsuperscript{\rm 2}, YoungJoon Yoo\textsuperscript{\rm 1,2}\corresponding}
\affiliations{\textsuperscript{\rm 1}Department of Artificial Intelligence, Chung-Ang University, Seoul, Republic of Korea\\
\textsuperscript{\rm 2}SNUAILAB, Seoul, Republic of Korea\\
q7011805@cau.ac.kr, above0620@snuailab.ai, yjyoo3312@cau.ac.kr}

\begin{document}
\maketitle

\begin{abstract}
Adjacent low-dose CT slices contain much of the same anatomy, but a structure visible on one slice may have no counterpart on the next. ADAPT restores a target slice from its noisy observation and at least one noisy neighbor, without pretraining. It estimates a sparse residual after alignment. The residual corrects the registration error; its magnitude determines how much the denoiser learns from the neighbor at each pixel. On AAPM-Mayo and Piglet, transferring the fitted networks to successive targets gave the highest mean PSNR among the evaluated methods that used no clean training targets. On LIDC-IDRI, ADAPT fitted from scratch to each target gave higher mean PSNR than the competing clean-target-free methods at all three photon counts. After an initial fit at the center of an AAPM-Mayo scan, 32 updates per subsequent target took 0.47 seconds, $21.0\times$ faster than the fastest measured slice-wise test-time optimization baseline.
Code will be released at \url{https://github.com/cv-cho/ADAPT}.
\end{abstract}

\section{Introduction}
\label{sec:introduction}
Reducing CT radiation dose lowers the number of detected photons, increasing signal-dependent noise and streak artifacts; photon starvation and electronic noise become especially harmful along highly attenuating paths~\cite{mori2013photon,boas2012ct,duan2013electronic,zhang2024review}. Deployment adds distribution shift across commercial scanners and between simulated and clinical low-dose CT (LDCT)~\cite{Li_2023_GANNETL}. When no clean targets are available for site-specific retraining, test-time optimization (TTO) can instead fit a network to the noisy observation itself~\cite{Zhao_2024_AdaptNet}. Applied to a CT scan, this requires a new fit for every slice, even though neighboring targets contain much of the same anatomy.

Adjacent CT slices offer additional anatomical context that extends through the scan~\cite{Zhou_2024_NSN2N,niu2023noise2sim,Xu_2021_Deformed2Self,cho2026ngps}. They are not repeated measurements. A vessel can shift between slices, and the last cross-section of a nodule may have no counterpart on the next slice. Averaging the former without alignment blurs it; trying to align the latter asks a deformation field to explain a structure that has left the plane. Neither difference should automatically be treated as noise.

\begin{figure*}[t]
    \centering
    \includegraphics[width=0.495\textwidth]{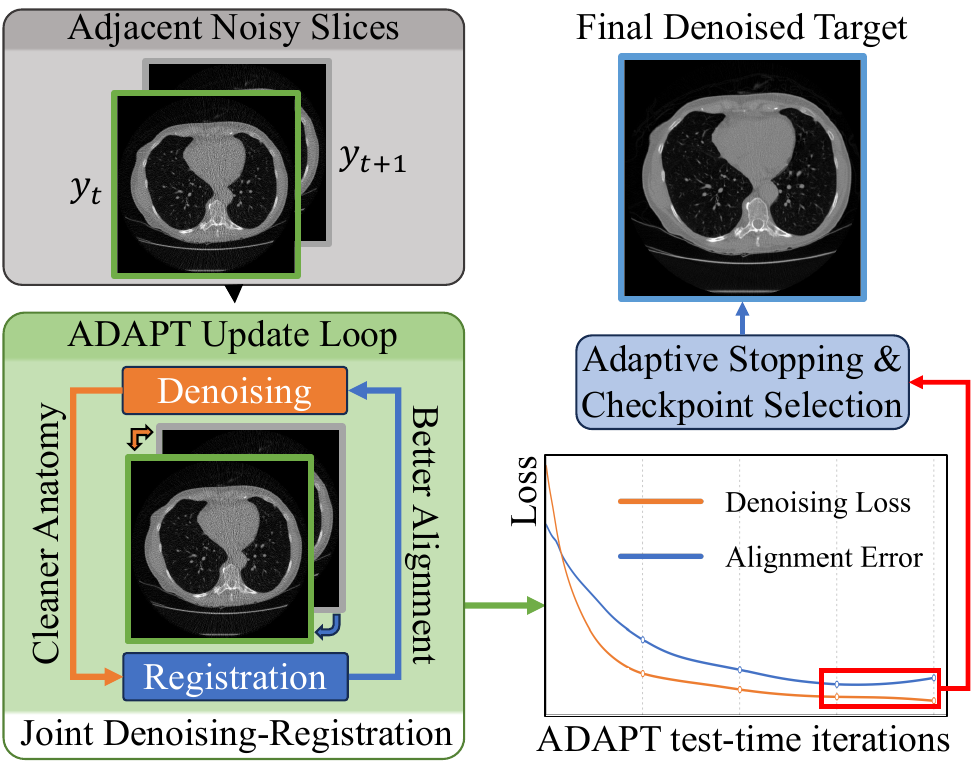}\hfill
    \includegraphics[width=0.495\textwidth]{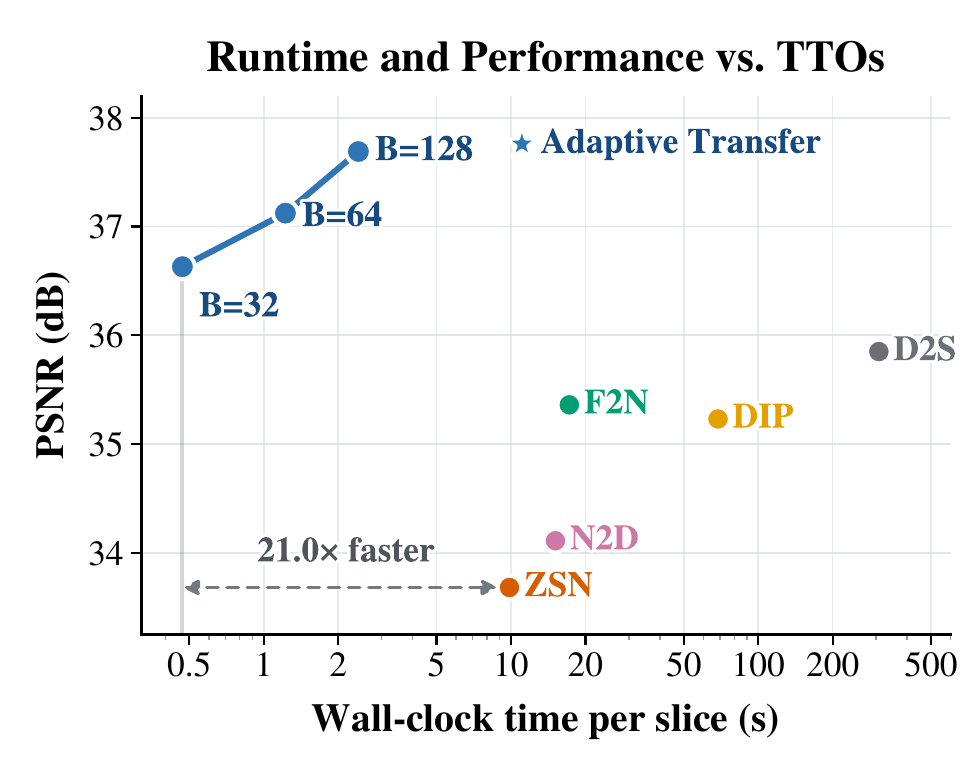}
    \caption{Left: schematic of the two-slice fit. The denoiser predicts the target from its noisy observation, while registration aligns its neighbor. The schematic loss curves illustrate how a checkpoint is selected. Right: AAPM-Mayo PSNR versus wall-clock time (log scale). Transfer times exclude the initial fit, whereas the other slice-wise methods start from scratch. ZSN, N2D, F2N and D2S denote ZS-N2N, Noise2Detail, Filter2Noise and Deformed2Self.}
    \label{fig:teaser}
\end{figure*}

Existing LDCT restoration methods only partially address this ambiguity. Same-position supervision can blur displaced anatomy, while rejecting all large differences can discard useful cross-slice information~\cite{Xu_2021_Deformed2Self,Jeon_2025_MSR2AUNet}. Figure~\ref{fig:teaser} (left) illustrates the alternative. ADAPT fits a denoiser and a deformation field to the local noisy observations. A signed residual accounts for disagreement that remains after alignment; the solver uses it to correct the deformation fit and to reduce the weight assigned to an unreliable neighbor. The target remains the input to the denoiser. The residual is never used as a clean label.

Efficiency is a complementary obstacle. Under a common AAPM-Mayo protocol, slice-wise TTO baselines take roughly 10--308 seconds per target (Fig.~\ref{fig:teaser}, right). Stopping early can shorten each fit, but restarting from scratch still discards what the networks learned one slice away. In an ordered scan, we start at the center and transfer only the fitted weights along each direction. Each target keeps the same objective and uses its own noisy observations, starting from the weights fitted on the preceding slice.

We test the two roles of the residual separately at the last annotated cross-section of a lung nodule, where the neighbor no longer contains an annotated counterpart. We assess stopping by comparing the selected checkpoint with the highest-PSNR checkpoint on the same trajectory. For sequential restoration, we report both subsequent-slice latency and the average cost including the initial fit.

\section{Related Work}
\label{sec:related_work}
\paragraph{Traditional Filtering and Intra-slice Self-Supervision.}
Classical LDCT restoration applies hand-designed filters or regularizers such as NLM~\citep{Buades_2005_NLM}, BM3D~\citep{Dabov_2007_BM3D}, and TV~\citep{rudin1992nonlinear}, but may blur subtle structures or leave artifacts under severe corruption~\citep{kaur2018comprehensive,zubair2024enabling}. Clean-target-free methods construct supervision from noisy images through blind spots or data splitting, including Noise2Void~\citep{Krull_2019_N2V}, Noise2Self~\citep{Batson_2019_N2S}, Self2Self~\citep{quan2020self2self}, and Neighbor2Neighbor~\citep{Huang_2021_NB2NB}, while Noisier2Noise~\citep{moran2020noisier2noise}, Noise2Info~\citep{wang2023noise2info}, and GR2R~\citep{monroy2025generalized} address broader noise settings.
\paragraph{Single-Image Fitting and External Priors.}
Single-image TTO needs no training set, but a DIP-style fit can eventually reproduce noise~\citep{Ulyanov_2018_DIP,jo2021rethinking,kim2026guidnoise}. SURE-DIP~\citep{john2021deep}, ZS-N2N~\citep{Mansour_2023_ZSN2N}, Noise2Detail~\citep{chobola2025lightweight}, and Filter2Noise~\citep{Sun_2025_Filter2Noise} improve stability or efficiency without using adjacent slices. WIA-LD2ND~\citep{Zhao2024WIALD2ND}, Dn-Dp~\citep{Liu2025DnDp}, NEED~\citep{Gao2025NEED}, and AdaptNet~\citep{Zhao_2024_AdaptNet} instead draw on normal-dose data or pretrained priors.

\paragraph{Stopping and sequential optimization.}
Single-image and slice-wise methods use fixed budgets or early stopping~\citep{Ulyanov_2018_DIP,Mansour_2023_ZSN2N,chobola2025lightweight,Sun_2025_Filter2Noise,Xu_2021_Deformed2Self}. Jo et al.~\citeyearpar{jo2021rethinking} derive a reference-free stopping criterion for single-image DIP denoising under Gaussian noise. Our stopping rule instead monitors the registration and denoising losses of a fit to neighboring slices. Reusing the previous fit can shorten optimization even when the budget is fixed.

\paragraph{Learning from neighboring observations.}
Video denoisers exploit repeated observations in nearby frames~\citep{dewil2021self,chen2025spatiotemporal,claus2019videnn}. DeCoLearn couples reconstruction and registration of unregistered measurements without ground truth~\citep{gan2022deformation}; Deformed2Self uses alignment for self-supervised denoising~\citep{Xu_2021_Deformed2Self}. Noise2Sim excludes dissimilar pixels~\citep{niu2023noise2sim}, and NS-N2N weights neighboring-slice pairs~\citep{Zhou_2024_NSN2N}. Our distinction is what happens after alignment: a sparse residual changes both the fit of the deformation and the weight assigned to the aligned neighbor during denoising.

\begin{figure*}[t]
    \centering
    \includegraphics[width=\linewidth]{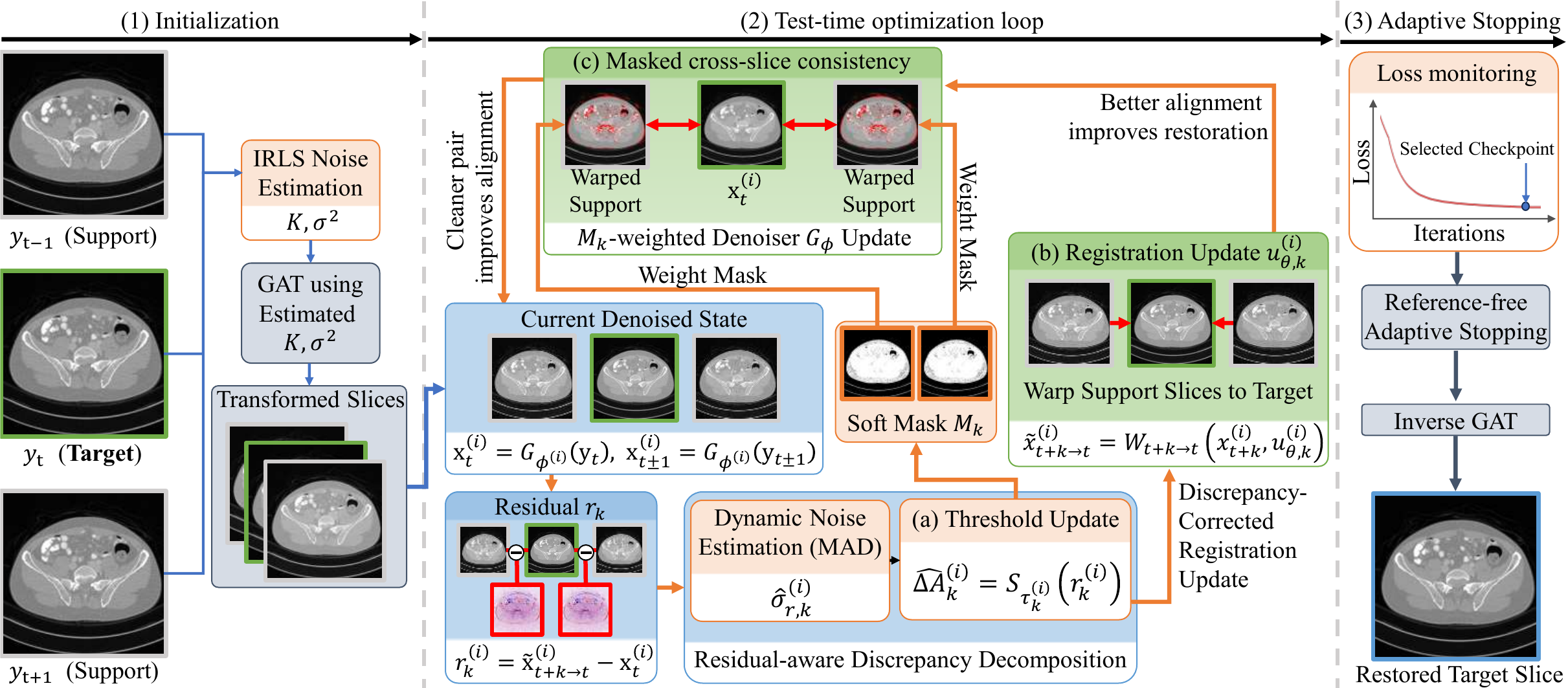}
    \caption{ADAPT with one target and two noisy supports ($N=3$). Left: iteratively reweighted least squares calibrates the generalized Anscombe transform (GAT) once for the three slices. Center: (a) after warm-up, registration uses detached moving-average denoiser outputs. At each update, aligned residuals from valid pixels in both supports set one threshold via their median absolute deviation. Soft-thresholding gives a signed correction for each support; its magnitude determines the denoising weight. (b) Registration applies the correction on the target grid and warps it to the support grid for the reverse comparison. (c) The soft weights govern both predictions between aligned noisy slices and the consistency penalty between their denoised estimates. Right: adaptive stopping selects the joint checkpoint; inverse GAT returns its output to the pre-GAT intensity scale.}
    \label{fig:method_overview}
\end{figure*}

\section{Proposed Method}
\label{sec:method}
ADAPT restores a target LDCT slice from the target and nearby noisy observations, called supports. Figure~\ref{fig:method_overview} shows the default three-slice input: one target, its predecessor and its successor. Here $N$ is the total number of slices in the local fit. At $N=2$, the only support is the next slice in physical order. Write $\Omega$ for the two-dimensional target grid and $\mathcal I_N$ for the nonzero support offsets. The same denoiser processes every input slice. Support estimates guide the fit, and we return the denoised image on the target grid.
\subsection{Discrepancy-aware Objective}
\label{subsec:formulation}

Let $y_j:\Omega\to[0,1]$ be an observed slice and $z_j=\mathcal{T}_{K,\sigma}(y_j)$ its generalized Anscombe transform (GAT)~\citep{makitalo2012optimal}. Before optimization, we estimate the gain $K$ and variance $\sigma^2$ by robust regression on the local noisy slices. The fit relates local intensity to variation between reconstructed slices, which can reflect both noise and anatomical differences. We use the resulting calibration to reduce the dependence of noise variance on intensity. For latent target anatomy $x_t$, a support-to-target pull field $u_k$, and a target-grid innovation $\Delta A_k$, we write
\begin{equation}
\begin{aligned}
z_t&=x_t+\epsilon_t,\\
W(z_{t+k},u_k)
&=x_t+\Delta A_k+\widetilde{\epsilon}_{t+k},
\qquad k\in\mathcal{I}_N .
\end{aligned}
\label{eq:obs}
\end{equation}
Here \(\epsilon_t\) and \(\widetilde{\epsilon}_{t+k}\) denote residual stabilized-domain corruption before and after support resampling. The pull warp \(W(a,u)(p)=a(p+u(p))\), implemented by differentiable interpolation, samples a source image on the output-grid coordinates \(p\in\Omega\); \(W_b\) and \(W_0\) below distinguish border and zero padding. Thus \(\Delta A_k\) follows the aligned-support-minus-target sign convention. It represents only the localized residual structure unexplained by smooth deformation; the anatomy itself is not assumed sparse, nor is \(\Delta A_k\) treated as an independently verified label. The corresponding pairwise latent energy is
\begin{equation}
\begin{aligned}
E_k(x_t,u_k,\Delta A_k)
&=\frac{1}{2}\|z_t-x_t\|_2^2\\
&\quad+\frac{1}{2}
\|W(z_{t+k},u_k)-x_t-\Delta A_k\|_2^2\\
&\quad+\lambda_u\mathcal{R}(u_k)
+\lambda_{A,k}\|\Delta A_k\|_1 .
\end{aligned}
\label{eq:full_energy}
\end{equation}
Equation~\eqref{eq:full_energy} assigns different roles to a smooth deformation and a sparse residual. It does not imply that the two are uniquely identifiable. In the implemented solver, we replace the first term with prediction of the aligned noisy neighbor.
\subsection{Neural Parameterization}
\label{subsec:parameterization}

ADAPT parameterizes the anatomy with a shared, untrained conditional generator,
\begin{equation}
x_j^\phi=G_\phi(z_j),
\qquad j\in\{t\}\cup\{t+k:k\in\mathcal{I}_N\},
\label{eq:anatomy_param}
\end{equation}
where \(\phi\) are the generator weights and \(x_j^\phi\) is the current denoised estimate. Unlike a noise-input DIP~\citep{Ulyanov_2018_DIP}, \(G_\phi\) is conditioned on the observed slice and shared across the local target--support set. Only the target output is returned; support outputs are auxiliary. Deformation is represented by a support-offset-conditioned stationary velocity field:
\begin{equation}
\begin{aligned}
v_{\theta,k}(p)&=F_\theta(p,k),\\
\varphi_{\theta,k}^{\pm}
&=\operatorname{Exp}(\pm v_{\theta,k}),\qquad
u_{\theta,k}^{\pm}=\varphi_{\theta,k}^{\pm}-\mathrm{Id},\\
\mathcal{R}_{\mathrm{disc}}(v_{\theta,k})
&=\frac{1}{2}\left(
\left\langle(\Delta_xv_{\theta,k})^2\right\rangle
+\left\langle(\Delta_yv_{\theta,k})^2\right\rangle
\right).
\end{aligned}
\label{eq:def_param}
\end{equation}
Here \(\theta\) are the deformation-network weights, \(\mathrm{Id}\) is the identity map, and each \(\langle\cdot\rangle\) averages all valid finite-difference entries. Evaluated by scaling-and-squaring, \(u_{\theta,k}^{+}\) is a pull field on the target output grid that samples the support, whereas \(u_{\theta,k}^{-}\) is defined on the support output grid and samples the target. In particular, \(u_{\theta,k}^{-}=\operatorname{Exp}(-v_{\theta,k})-\mathrm{Id}\) is not the pointwise negation of \(u_{\theta,k}^{+}\). The solver estimates the innovation directly from the aligned residual.

\subsection{Alternating Test-time Optimization}
\label{subsec:optimization}

Each iteration performs a sparse proximal update, a deformation update, and an anatomy update; iteration superscripts are omitted below. Pairwise losses are averaged over \(k\in\mathcal{I}_N\), and the two neural blocks are differentiated separately.

\paragraph{Sparse innovation update.}
Let \(\bar G\) be an exponential-moving-average (EMA) copy of \(G_\phi\) and \(\operatorname{sg}\) denote stop-gradient. After cold-start warm-up, the registration images are \(q_j=\operatorname{sg}[\bar G(z_j)]\); the warm-up interpolation from \(z_j\) is detailed in the technical appendix. Let \(V\) be the common target foreground and let \(H_k^+\) and \(H_k^-\) be its direction-specific intersections with geometric warp validity on the target and support output grids, respectively. The target-grid residual, pooled robust scale, and proximal update are
\begin{equation}
\begin{aligned}
r_k&=W_b(q_{t+k},u_{\theta,k}^{+})-q_t,\\
\mathcal{P}&=\{(k,p):H_k^+(p)=1\},\\
\widehat{\sigma}_{r}
&=\operatorname{MAD}_{\mathcal{P}}\!\left(\{r_k(p)\}\right),
\qquad \tau=3\widehat{\sigma}_{r},\\
\widehat{\Delta A}_k&=\mathcal{S}_{\tau}(r_k),\\
M_k&=H_k^+\odot\max\!\left\{10^{-6},
\exp\!\left(-\frac{|\widehat{\Delta A}_k|}{s_{\mathrm{GAT}}\gamma}\right)\right\}.
\end{aligned}
\label{eq:soft_thresholding}
\end{equation}
Here \(\mathcal{S}_\tau(a)=\operatorname{sign}(a)\max(|a|-\tau,0)\) is applied element-wise, \(\operatorname{MAD}_{\mathcal P}(r)=\operatorname{median}_{\mathcal P}|r-\operatorname{median}_{\mathcal P}r|/\Phi^{-1}(0.75)\), and \(\odot\) denotes element-wise multiplication. Thus one robust threshold is shared across supports, while \(\widehat{\Delta A}_k\) and \(M_k\) remain support-specific. The GAT scale is \(s_{\mathrm{GAT}}=2/\sqrt K\), while \(\gamma>0\) controls the decay of \(M_k\in[0,1]^\Omega\). Eq.~\eqref{eq:soft_thresholding} is the exact \(\ell_1\)-proximal step for each current plug-in coefficient \(\lambda_{A,k}=\tau\); recomputing MAD makes the overall procedure an adaptive block solver rather than coordinate descent on one fixed-threshold energy. We fix \(\gamma=0.005\) across datasets.

\paragraph{Deformation update.}
With \(q_k^+=W_b(q_{t+k},u_{\theta,k}^{+})\), \(q_k^-=W_b(q_t,u_{\theta,k}^{-})\), and the support-grid correction \(\widehat{\Delta A}_k^-=W_0(\widehat{\Delta A}_k,u_{\theta,k}^{-})\), registration minimizes
\begin{equation}
\begin{aligned}
\mathcal{L}_{\mathrm{reg}}^{(k)}(\theta)
&=\frac{1}{2}\Bigl(
\|q_k^+-\widehat{\Delta A}_k-q_t\|_{H_k^+}^2\\
&\hspace{4.2em}
+\|q_k^-+\widehat{\Delta A}_k^--q_{t+k}\|_{H_k^-}^2
\Bigr)\\
&\quad+\lambda_u\mathcal{R}_{\mathrm{disc}}(v_{\theta,k}).
\end{aligned}
\label{eq:loss_reg}
\end{equation}
The forward component is the target-grid fidelity induced by Eq.~\eqref{eq:obs}; the backward component stabilizes the reverse fit by transporting that same innovation onto the support grid. For either binary mask \(H\), \(\|a\|_H^2\) is the mean of \((a/s_{\mathrm{GAT}})^2\) over \(H=1\). Registration uses only the binary masks \(H_k^\pm\) to restrict each comparison to valid foreground pixels. Detaching \(q_j\) keeps the denoiser fixed while this step updates \(\theta\). 

\paragraph{Anatomy update.}
Let \(\widetilde z_k=\operatorname{sg}[W_b(z_{t+k},u_{\theta,k}^{+})]\), and detach \(M_k\) during this block. ADAPT minimizes the compact predictive objective
\begin{equation}
\begin{aligned}
\mathcal{L}_{\mathrm{rest}}^{(k)}
&=\|G_\phi(z_t)-\widetilde z_k\|_{M_k}^{2}\\
&\quad+\lambda_b\|G_\phi(\widetilde z_k)-z_t\|_{M_k}^{2}\\
&\quad+\lambda_c
\|G_\phi(z_t)-G_\phi(\widetilde z_k)\|_{M_k}^{2}.
\end{aligned}
\label{eq:loss_rest}
\end{equation}
Here \(\lambda_b,\lambda_c\geq0\) weight backward prediction and estimate consistency, and
\[
\|a-b\|_{M_k}^{2}
=
\frac{\sum_{p\in\Omega}M_k(p)
\bigl((a(p)-b(p))/s_{\mathrm{GAT}}\bigr)^2}
{\sum_{p\in\Omega}M_k(p)},
\]
where the valid-mask construction guarantees a positive denominator. The first two terms form an approximate bidirectional Noise2Noise-style predictive surrogate~\citep{Lehtinen_2018_N2N}. Adjacent slices and the data-dependent \(M_k\) do not satisfy an exact unbiased-risk identity; the statistical interpretation assumes that the aligned neighbor's remaining noise has zero conditional mean given the predictor input. The third term penalizes disagreement between the denoised estimates. All three terms use \(M_k\); the innovation enters this loss only through that weight. The objective omits direct self-reconstruction, \(\|G_\phi(z_t)-z_t\|_2^2\). Where the weight is small, disagreement with the neighbor carries little penalty, so the prediction there relies mainly on the target input and the denoiser weights shared across the image.
\paragraph{Optimization and checkpoint selection.}
Algorithm~\ref{alg:target_fit} gives the update order. Let $\ell_j$ be the sum of registration and restoration losses, each averaged over supports, evaluated before update pair $j$. Within a resolution stage we monitor
\[
S_j=\frac{1}{100}\sum_{i=j-99}^{j}\ell_i .
\]
After burn-in, we retain the current state whenever $S_j$ improves on the retained score by more than $10^{-6}$. A stage ends after 100 consecutive eligible evaluations without such an improvement. The retained state precedes the optimizer steps. Scratch fits start at half resolution and continue at full resolution if updates remain within the shared 2,500-update limit. Transferred fits use full resolution throughout.

\begin{algorithm}[tb]
\caption{ADAPT optimization for a target slice}
\label{alg:target_fit}
\renewcommand{\algorithmicrequire}{\textbf{Input:}}
\renewcommand{\algorithmicensure}{\textbf{Output:}}
\begin{algorithmic}
\REQUIRE Noisy target, supports and initial weights $(\phi,\theta)$.
\STATE Fit $(K,\sigma^2)$; set $z_i\gets\mathcal{T}_{K,\sigma}(y_i)$.
\STATE Reset both optimizer states.
\FOR{each resolution stage with budget remaining}
    \STATE $\bar G\gets G_\phi$; reset the stopping history.
    \LOOP
        \STATE Update $\bar G$; form detached registration inputs $q_i$.
        \STATE $r_k\gets W_b(q_{t+k},u_{\theta,k}^{+})-q_t$; $\tau\gets3\operatorname{MAD}_{\mathcal P}(r)$.
        \STATE $\widehat{\Delta A}_k\gets\mathcal S_\tau(r_k)$; form $M_k$ from $|\widehat{\Delta A}_k|$~\eqref{eq:soft_thresholding}.
        \STATE Evaluate $\mathcal L_{\rm reg}$ with $\widehat{\Delta A}_k$ and its reverse warp~\eqref{eq:loss_reg}.
        \STATE Evaluate $\mathcal L_{\rm rest}$ with fixed $\widetilde z_k$ and $M_k$~\eqref{eq:loss_rest}.
        \STATE $\ell_j\gets\mathcal L_{\rm reg}+\mathcal L_{\rm rest}$ at the current $(\phi,\theta)$.
        \STATE Adaptive: save this state if eligible and $S_j$ improves.
        \STATE Break at the cap or an adaptive plateau.
        \STATE $\theta\gets\operatorname{Adam}_{\theta}(\theta,\nabla_\theta\mathcal L_{\rm reg})$.
        \STATE $\phi\gets\operatorname{Adam}_{\phi}(\phi,\nabla_\phi\mathcal L_{\rm rest})$.
    \ENDLOOP
    \STATE Restore the adaptive checkpoint, if one was saved.
\ENDFOR
\ENSURE $\widehat{x}_t=\mathcal I^{\rm cf}_{K,\sigma}(G_\phi(z_t))$; online weights $(\phi,\theta)$.
\end{algorithmic}
\end{algorithm}

We use a five-layer denoiser and a deformation network of hidden width 128. Both use Adam at $5\times10^{-4}$ on AAPM-Mayo and $10^{-3}$ on LIDC-IDRI and Piglet.

\begin{table*}[t]
\centering
{\small
\setlength{\tabcolsep}{1.5pt}
\begin{tabular}{@{}lccccc@{\hspace{4pt}}ccccc@{}}
\toprule
\multirow{2}{*}{\textbf{Method}} & \multicolumn{5}{c}{\textbf{AAPM-Mayo (Quarter-Dose CT)}} & \multicolumn{5}{c}{\textbf{Piglet (5\% Ultra-Low-Dose CT)}} \\
\cmidrule(lr){2-6} \cmidrule(l){7-11}
 & \textbf{PSNR}$\uparrow$ & \textbf{SSIM}$\uparrow$ & \textbf{FSIM}$\uparrow$ & \textbf{HFEN}$\downarrow$ & \textbf{GMSD}$\downarrow$ & \textbf{PSNR}$\uparrow$ & \textbf{SSIM}$\uparrow$ & \textbf{FSIM}$\uparrow$ & \textbf{HFEN}$\downarrow$ & \textbf{GMSD}$\downarrow$ \\
\midrule
Baseline (Noisy) & 30.30 & 0.7222 & 0.8772 & 0.3363 & 0.0874 & 32.67 & 0.8604 & 0.9237 & 0.4774 & 0.0812 \\
\midrule
\multicolumn{11}{@{}l}{\textit{Self-Supervised: Noisy-Dataset Based}} \\
\midrule
Noise2Info \cite{wang2023noise2info} & 33.65 & 0.8364 & 0.8981 & 0.3076 & 0.0831 & 32.96 & 0.9167 & 0.8919 & 0.5202 & 0.0822 \\
Noise2Sim \cite{niu2023noise2sim} & \underline{37.38} & \textbf{0.9155} & 0.9419 & \underline{0.1934} & 0.0359 & \underline{34.04} & 0.9358 & 0.9434 & 0.4174 & \underline{0.0584} \\
\midrule
\multicolumn{11}{@{}l}{\textit{Self-Supervised: Zero-shot (Single-slice)}} \\
\midrule
DIP \cite{Ulyanov_2018_DIP} & 35.23 & 0.7895 & 0.8804 & 0.2766 & 0.0426 & 33.38 & 0.9328 & 0.9316 & 0.4502 & 0.0647 \\
Noise2Detail \cite{chobola2025lightweight} & 34.11 & 0.8275 & 0.9185 & 0.2724 & 0.0585 & 32.81 & 0.8680 & 0.8976 & 0.5067 & 0.0796 \\
Filter2Noise \cite{Sun_2025_Filter2Noise} & 35.36 & 0.8334 & 0.9265 & 0.2895 & 0.0625 & 32.94 & 0.8949 & 0.9127 & 0.4951 & 0.0741 \\
\midrule
\multicolumn{11}{@{}l}{\textit{Self-Supervised: Zero-shot (Multi-slice)}} \\
\midrule
Deformed2Self \cite{Xu_2021_Deformed2Self} & 35.85 & 0.8662 & 0.9144 & 0.2299 & 0.0377 & 33.42 & 0.9339 & 0.9277 & 0.4478 & 0.0622 \\
NS-N2N \cite{Zhou_2024_NSN2N} & 35.91 & 0.8584 & 0.9235 & 0.2325 & 0.0396 & 33.85 & 0.9272 & 0.9392 & 0.4283 & 0.0600 \\
\midrule
\textbf{Ours ($N=2$)} & 37.05 & 0.9017 & \underline{0.9496} & 0.1994 & \underline{0.0326} & 33.97 & 0.9372 & 0.9435 & 0.4164 & 0.0592 \\
\textbf{Ours ($N=3$)} & 37.10 & 0.9021 & \textbf{0.9497} & 0.1989 & \textbf{0.0325} & 34.02 & \textbf{0.9383} & \underline{0.9442} & \underline{0.4141} & 0.0587 \\
\textbf{Ours ($N=3$, Adaptive Transfer)} & \textbf{37.76} & \underline{0.9094} & 0.9367 & \textbf{0.1800} & 0.0340 & \textbf{34.06} & \underline{0.9380} & \textbf{0.9443} & \textbf{0.4121} & \textbf{0.0580} \\
\bottomrule
\end{tabular}
}
\caption{Clean-target-free results on AAPM-Mayo quarter-dose and Piglet 5\% CT. Best and second-best entries are \textbf{bold} and \underline{underlined}. The $N=2$ and $N=3$ rows are scratch fits; Adaptive Transfer warm-starts both networks. The technical appendix reports supervised references and variability across seeds.}
\label{tab:aapm_piglet_results}
\end{table*}

\paragraph{Inter-slice weight transfer.}
We fit the eligible slice nearest the scan midpoint in physical $z$ from scratch. Two independent copies of its denoiser and registration weights initialize chains running toward opposite ends of the scan. At each subsequent target, Adaptive Transfer passes the checkpoint selected by the stopping rule; Budgeted Transfer passes the weights after exactly $B$ update pairs, without rollback. Only the online weights are transferred. Adam moments and the EMA teacher are reinitialized, and noise parameters, residuals and reliability weights are estimated from the new observations. The restored slice $\widehat{x}_t=\mathcal I^{\mathrm{cf}}_{K,\sigma}(G_{\phi^\star}(z_t))$ is not an input to the next fit; $\mathcal I^{\mathrm{cf}}$ denotes the closed-form approximation to the unbiased GAT inverse.

\section{Experiments}
\subsection{Experimental setup}
\label{subsec:experimental_setup}
\begin{figure*}[t]
    \centering
    \includegraphics[width=\textwidth]{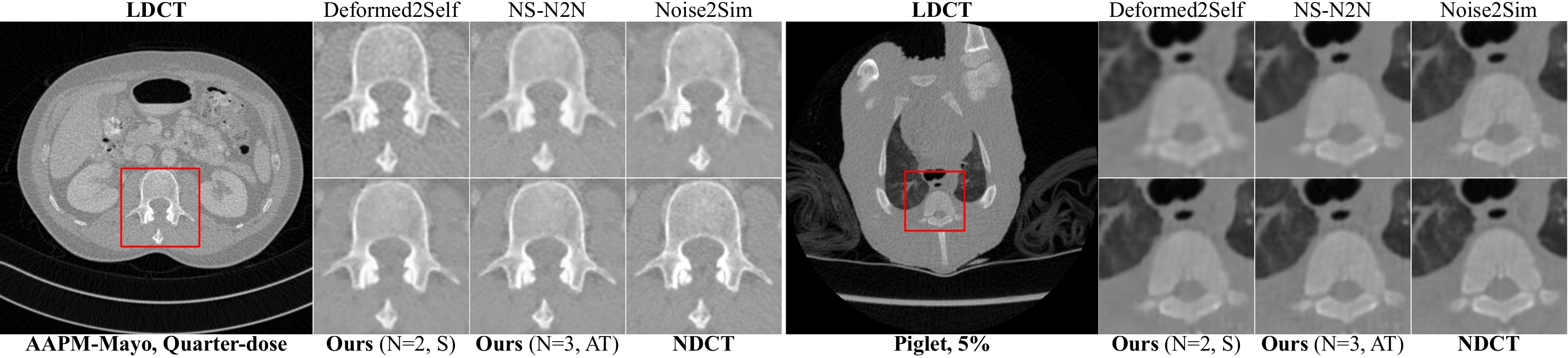}
\caption{AAPM-Mayo (left) and Piglet (right). Each crop shows the boxed region in the low-dose input. ADAPT uses one support from scratch (S) or two with Adaptive Transfer (AT); NDCT is the normal-dose reference.}
    \label{fig:qualitative_aapm_piglet}
\end{figure*}

\paragraph{Datasets.}
AAPM-Mayo~\citep{McCollough_2017_AAPM} provides quarter-dose abdominal CT. For Piglet~\citep{yi2018sharpness}, we use paired 5\% and full-dose acquisitions of the same animal. For LIDC-IDRI~\citep{Armato_2011_LIDC}, we project the reference lung CT images, apply Poisson noise at 12,500, 25,000 and 50,000 photons, and reconstruct by filtered backprojection. Varying the photon count changes the simulated dose while keeping the reference slices fixed.

\begin{figure*}[t]
    \centering
    \includegraphics[width=0.43\textwidth]{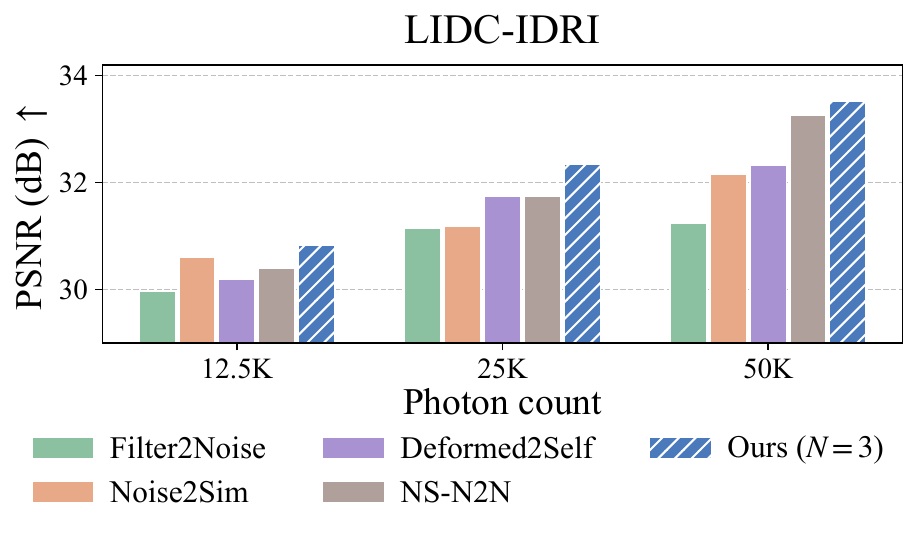}\hfill
    \includegraphics[width=0.55\textwidth]{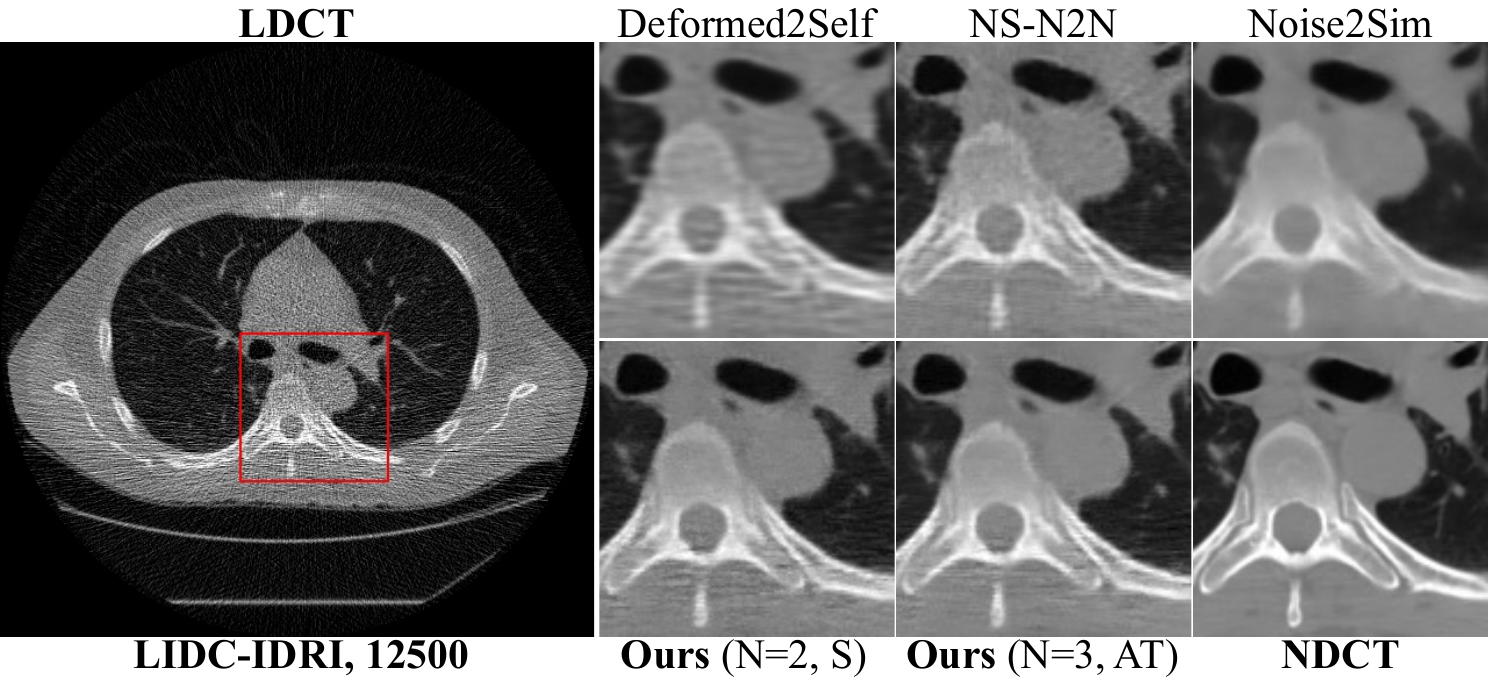}
\caption{LIDC-IDRI. Left: mean PSNR at three photon counts (ADAPT: two supports, no transfer). Right: the same 12,500-photon crop for the baselines, scratch ADAPT (one support), Adaptive Transfer (two) and the normal-dose reference.}
    \label{fig:lidc_noiselevel_summary}
\end{figure*}

\paragraph{Evaluation metrics.}
We evaluate restored images on the $[0,1]$ intensity scale. AAPM uses the 0.5th and 99.5th raw-intensity percentiles, Piglet uses the $[-1024,1024]$ HU window, and LIDC uses the normalized reconstructed images. We report PSNR and SSIM~\cite{Wang_2004_SSIM} for signal fidelity and structural similarity on all three datasets. For AAPM-Mayo and Piglet, we additionally report FSIM~\cite{Zhang_2011_FSIM} for feature preservation and HFEN~\cite{Ravishankar_2011_HFEN} and GMSD~\cite{Xue_2014_GMSD} for high-frequency and gradient fidelity.
\paragraph{Protocol.}
Supervised and dataset-trained self-supervised methods use the designated training splits: eight training and two test volumes on AAPM, and 36 training and four test patients on LIDC. For Piglet, every sixth slice is held out for testing; training and test slices come from the same animal. ADAPT uses neighboring noisy slices when restoring an eligible target and has no offline training phase. Full-dose images are used to train the supervised references; for ADAPT they are used only for evaluation, never for registration, residual estimation, stopping or transfer. NS-N2N fits an entire volume, so we report its quality but do not time it as an independent slice-wise optimizer.

\paragraph{Continual protocol.}
Unless stated otherwise, $N=3$. Each budget starts two independent chains from the same adaptively fitted central slice, one in each direction. For each seed we average quality and time over subsequent targets, excluding the central slice, then average over seeds 42, 1234 and 2026. We compare elapsed time on one RTX~5090 because the work per update varies by method. Budgeted times include calibration, model construction, weight loading, optimization and inverse transformation, but exclude reading or writing images and computing image-quality metrics.

\subsection{Restoration quality}
\label{subsec:main_results}
\paragraph{AAPM-Mayo and Piglet.}
Table~\ref{tab:aapm_piglet_results} compares methods that do not use clean training targets. On AAPM-Mayo, transferring both networks increased mean PSNR from 37.10 to 37.76~dB. Scratch ADAPT gave the best FSIM and GMSD among the listed methods, Adaptive Transfer the lowest HFEN, and Noise2Sim the highest SSIM. The supervised RED-CNN~\citep{chen2017low} and ESAU-Net~\citep{chen2023ascon} references reached 38.35 and 38.48~dB, respectively; their full results are reported separately in the technical appendix. On Piglet, Adaptive Transfer had the best mean PSNR, FSIM, HFEN and GMSD in Table~\ref{tab:aapm_piglet_results}; scratch $N=3$ had the best SSIM. The PSNR difference between Adaptive Transfer and Noise2Sim was small (34.06 versus 34.04~dB), and its paired 95\% interval included zero. Figure~\ref{fig:qualitative_aapm_piglet} compares the methods at the same location within each dataset.

\paragraph{LIDC-IDRI.}
Scratch ADAPT had higher mean PSNR than all competing clean-target-free methods at each photon count (Fig.~\ref{fig:lidc_noiselevel_summary}); Noise2Sim led in SSIM. At 12,500 photons, ADAPT reached 30.84~dB versus 30.61~dB for Noise2Sim, with SSIM of 0.7980 versus 0.8686. The paired analysis at 12,500 photons instead compares Adaptive Transfer with each baseline on the same 538 targets from four patients (see appendix).

\begin{figure*}[t]
    \centering
    \includegraphics[width=\textwidth]{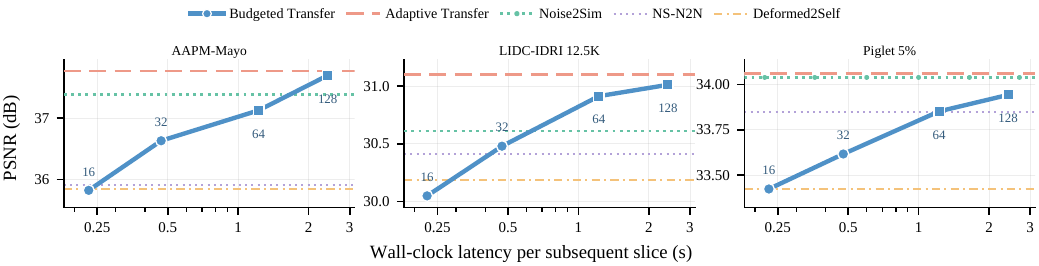}
\caption{PSNR versus time per subsequent target. Each blue point represents a separate budgeted run; its label gives the number of updates per target. All budgets start from the same central fit, whose cost is excluded here. Horizontal lines give the reference PSNR for Adaptive Transfer and the comparison methods.}
    \label{fig:quality_latency}
\end{figure*}

\subsection{What does the innovation contribute?}
\label{subsec:mechanism_ablation}
We first fit each target from scratch with two neighbors. Removing the innovation disables both the residual correction and the denoising weight. Hard masking instead rejects large residuals without correcting them. A third control fits registration first and holds it fixed while training the denoiser. Relative to full ADAPT, these changes lowered PSNR by 0.43, 0.26 and 0.21~dB, respectively, on AAPM-Mayo and by 1.22, 0.86 and 1.02~dB on LIDC at 12,500 photons. In a separate scratch comparison, fitting in the GAT domain increased PSNR over the original intensity-domain fit by 0.21, 0.57 and 0.12~dB on AAPM, LIDC and Piglet, respectively.

\paragraph{At the last annotated nodule section.}
We measured restoration error inside a target nodule contour when the next slice in physical order had no annotation for that nodule. For each such LIDC-IDRI target, we fitted ADAPT from scratch using only that neighbor as support. Table~\ref{tab:nodule} reports the mean absolute error (MAE) against the reference inside the target contour. We used the contours and the reference only after fitting, to score each restoration in the same region.

\begin{table}[!htb]\centering
\begin{tabular}{@{}lr@{}}\toprule
Restoration setting & Nodule MAE $\downarrow$\\\midrule
Neither correction nor weight & 0.0401\\
Registration correction only & 0.0363\\
Denoising weight only & 0.0337\\
Both, without deformation & 0.0368\\
Both, with deformation (ADAPT) & \textbf{0.0319}\\\bottomrule
\end{tabular}
\caption{Nodule restoration on LIDC-IDRI at 12,500 photons ($N=2$, three seeds). MAE compares each restoration to the reference inside the same target contours on the $[0,1]$ scale. The annotation ends at the target slice; the nodule may still be visible in the adjacent support. The no-deformation control retains both correction and weighting with an identity warp.}
\label{tab:nodule}
\end{table}

Inside the annotated contours, weighting alone gave lower MAE than correction alone (0.0337 vs. 0.0363). With both roles disabled, MAE reached 0.0401. Using both gave the lowest error with learned alignment (0.0319), compared with 0.0368 when the warp was fixed to the identity.

\subsection{Stopping and processing time}
\label{subsec:budgeted_operation}
\paragraph{Reference-free selection.}
For each target and seed, we compared the checkpoint selected from noisy inputs with the checkpoint yielding the highest reference PSNR on the same optimization trajectory. The clean target was used only after fitting to identify this second checkpoint. The mean PSNR gap was 0.09~dB on AAPM-Mayo, 0.11~dB on LIDC-IDRI at 12,500 photons and 0.08~dB on Piglet.

\begin{table}[!t]
\centering
{\small
\setlength{\tabcolsep}{1.8pt}
\begin{tabular}{@{}lrrrr@{}}
\toprule
\textbf{Method} & \textbf{Updates} &
\textbf{PSNR}$\uparrow$ & \textbf{SSIM}$\uparrow$ &
\textbf{Time (s)}$\downarrow$ \\
\midrule
DIP                    & 3000   & 35.23 & 0.7895 & 68.74 \\
ZS-N2N                 & 3000   & 33.68 & 0.8129 & 9.86 \\
Noise2Detail           & 2000   & 34.11 & 0.8275 & 15.13 \\
Filter2Noise           & 500    & 35.36 & 0.8334 & 17.22 \\
Deformed2Self          & 4100   & 35.85 & 0.8662 & 307.58 \\
\midrule
ADAPT (Scratch)        & 1571.5 & 37.10 & 0.9021 & 41.70 \\
ADAPT (Adaptive)       & 305.7  & \textbf{37.76} & \textbf{0.9094} & 11.07 \\
ADAPT (Budgeted-32)    & 32     & 36.63 & 0.8931 & \textbf{0.47} \\
ADAPT (Budgeted-64)    & 64     & 37.12 & 0.9024 & \underline{1.22} \\
ADAPT (Budgeted-128)   & 128    & \underline{37.69} &
\underline{0.9071} & 2.41 \\
\bottomrule
\end{tabular}
}
\caption{AAPM-Mayo restoration quality and time. Transfer times are per subsequent target; the other methods restart at each target. An ADAPT update comprises one registration step and one denoising step. Bold and underline indicate the best and second-best quality or time in this comparison.}
\label{tab:runtime_compact}
\end{table}

\paragraph{Cost per target.}
At $B=32$, subsequent targets took 0.469--0.477~s across the three datasets, with higher PSNR than Deformed2Self on each (Fig.~\ref{fig:quality_latency}). On AAPM-Mayo, the 32-update fit reached 36.63~dB and 0.8931 SSIM, above all measured slice-wise TTO baselines on both metrics (Table~\ref{tab:runtime_compact}). Allowing each subsequent fit to stop adaptively raised PSNR to 37.76~dB, but took 11.07~s per target. At 128 updates, the AAPM fit took 2.41~s and fell only 0.07~dB short of Adaptive Transfer. At the same budget, the gap was 0.09~dB on LIDC (12,500 photons) and 0.12~dB on Piglet.

With adaptive stopping in both cases, reusing the denoiser and registration weights on AAPM-Mayo reduced the mean update count from 1,571.5 per scratch fit to 305.7 per subsequent target. A fixed budget of 64 updates reached 37.12~dB in 1.22~s, compared with 37.10~dB in 41.70~s from scratch. At this budget, transfer therefore matched scratch PSNR to within 0.02~dB while reducing the time spent per target.

On AAPM-Mayo the initial fits took 42.07~s on L067 and 41.48~s on L096. Accounting for a full sequence requires counting this fit once, since the two directions share the same initial weights. For $n$ eligible targets, let $a$ be the time for the central target and $b$ the mean for the subsequent targets. The time per target including initialization is
\[
\bar t_n=\frac{a+(n-1)b}{n}=b+\frac{a-b}{n}.
\] At $B=32$, ADAPT averages 0.648~s per target including the central fits, versus 9.86~s for ZS-N2N: a $15.2\times$ speedup overall and $21.0\times$ on subsequent targets alone (Fig.~\ref{fig:teaser}).

\section{Conclusion}
ADAPT restores a noisy CT slice using its own observation and as few as one noisy neighbor, without pretraining. Its registration and denoising updates use the same discrepancy for different purposes: the signed correction limits the pull of unmatched structure on the deformation field, while its magnitude controls how strongly the aligned neighbor supervises the denoiser. Within annotated nodule contours, using both roles gave lower restoration error than either alone. In an ordered scan, the fitted weights initialize the next slice, which is restored from its own local set of noisy observations. This warm start supports reference-free stopping when the required number of updates is unknown, or a fixed budget when processing time matters.

\paragraph{Limitations.}
ADAPT assumes that smooth in-plane motion explains part of the difference between adjacent slices. Large gaps, abrupt anatomical changes or structured artifacts can violate that assumption. An innovation identifies a local mismatch whose cause can be ambiguous. A structure visible only in the target remains in the denoiser input, but there is no explicit loss term to preserve it where cross-slice supervision is weak. Weight transfer also leaves consistency between successive outputs unconstrained. These experiments do not establish diagnostic performance.

\section*{Acknowledgements}
This work was supported by the SNUAILAB, the Institute of Information
\& Communications Technology Planning \& Evaluation (IITP) grant funded
by the Korea government (MSIT) [RS-2021-II211341, Artificial Intelligence
Graduate School Program (Chung-Ang University) and RS-2022-II220124,
Development of Artificial Intelligence Technology for Self-Improving
Competency-Aware Learning Capabilities].
This work was also supported by the Korea government (Ministry of Science and ICT)
through the ``Advanced GPU Utilization Support Program'' (No.~05-26-05-0001).

\bibliography{references}
\clearpage
\appendix
\setcounter{table}{0}\setcounter{figure}{0}\setcounter{equation}{0}
\renewcommand{\thetable}{S\arabic{table}}
\renewcommand{\thefigure}{S\arabic{figure}}
\renewcommand{\theequation}{S\arabic{equation}}
\section{Data and solver details}
\label{app:implementation_details}
\paragraph{Data.}
For AAPM-Mayo, we use the 1.0~mm quarter-dose abdominal CT reconstructions from the Low-Dose CT Grand Challenge~\citep{McCollough_2017_AAPM}. The provided quarter-dose condition corresponds to 25\% of the full dose. We use eight training volumes and two held-out test volumes.

For LIDC-IDRI~\citep{Armato_2011_LIDC}, we use 36 training and four held-out test patients. To construct controlled low-dose inputs, the original DICOM images are converted to Hounsfield units, mapped to approximate linear attenuation coefficients, projected into the sinogram domain using the Radon transform, corrupted by Poisson noise at 12{,}500, 25{,}000, and 50{,}000 photon-count levels, and reconstructed using filtered backprojection. The resulting images are normalized to $[0,1]$ for evaluation.
For Piglet we use the 5\% filtered backprojection reconstruction and its full-dose pair from one repeated-acquisition volume. We hold out every sixth slice for testing, so training and test slices come from the same animal. The neighbors used by ADAPT generally belong to the index pool used for training dataset-based methods; ADAPT has no offline training phase. For all datasets only targets with all requested supports are eligible. $N=2$ uses offset $+1$ in physical order; there is no wrap-around or substitution of the other neighbor. $N=3$ uses offsets $-1,+1$.
For methods that require a noise-level input, we estimate it from the corresponding noisy volume and supply it through that method's documented interface. Except for NS-N2N, for which no official implementation was available and which we therefore reimplemented, baselines use the authors' released implementations and documented settings. Noise2Sim~\citep{niu2023noise2sim} is trained for 300 epochs and selected by its validation-best checkpoint; its primary result uses the full available noisy training split. Dataset-trained methods use separate models for each LIDC-IDRI photon count and Piglet dose level. The slice-wise TTO budgets are 3{,}000 updates for DIP~\citep{Ulyanov_2018_DIP}, 3{,}000 for ZS-N2N~\citep{Mansour_2023_ZSN2N}, 2{,}000 for Noise2Detail~\citep{chobola2025lightweight}, 500 for Filter2Noise~\citep{Sun_2025_Filter2Noise}, and 4{,}100 for Deformed2Self~\citep{Xu_2021_Deformed2Self}; Table~\ref{tab:zero_shot_tto_comparison} reports the corresponding measured runtime and parameter count. Because the work per update varies by method, we compare efficiency using elapsed time.
We used the datasets under their providers' terms. The source package includes the figures; CT volumes and third-party code are excluded.

\paragraph{Noise calibration.}
The generalized Anscombe transform (GAT)~\citep{makitalo2012optimal} for
an observed normalized intensity \(a\) is
\begin{equation}
\mathcal{T}(a)
=
2\sqrt{\max\!\left(
\frac{a}{K}
+
\frac{3}{8}
+
\frac{\sigma^2}{K^2},
\,0
\right)} ,
\label{eq:gat_app}
\end{equation}
where \(K>0\) is the Poisson gain and \(\sigma^2\geq0\) is the additive
Gaussian variance. Both are estimated only from the local noisy set. For each
support and foreground pixel, we form
\begin{equation}
\begin{aligned}
\mu_k(p)&=\frac{y_t(p)+y_{t+k}(p)}{2},\\
\nu_k(p)&=\frac{(y_t(p)-y_{t+k}(p))^2}{2},
\end{aligned}
\label{eq:irls_pair_statistics}
\end{equation}
and fit \(\nu\approx K\mu+\sigma^2\) over the pooled samples with
\(\mu_k(p)>b\). Starting from ordinary least squares, five Huber-IRLS
reweightings use the signed residual \(e=\nu-[\mu,1]\beta\), robust scale
\(\widehat{s}=\operatorname{median}|e-\operatorname{median}(e)|/0.67448975\),
cutoff \(c=\max(1.345\widehat{s},10^{-8})\), and weight
\(\min(1,c/\max(|e|,10^{-8}))\). The design must contain at least 64 samples,
have numerical rank two at relative tolerance \(10^{-10}\), and have condition
number at most \(10^6\). A finite negative intercept is truncated to zero;
invalid data or fits activate \((K,\sigma^2)=(1,0)\). Anatomical differences between neighboring slices can affect the fit.
The coefficients therefore serve as image-domain calibration parameters for the GAT. Predictions use the closed-form
approximation to the exact unbiased inverse, denoted by
\(\mathcal{I}^{\mathrm{cf}}_{K,\sigma}\), of \citet{makitalo2012optimal} and
are clipped to \([0,1]\).

\begin{table*}[!tp]
\centering
{\small\setlength{\tabcolsep}{2pt}
\begin{tabular*}{\linewidth}{@{\extracolsep{\fill}}ll|ccccc}
\toprule
\textbf{Dataset} & \textbf{Setting} 
& \textbf{PSNR} $\uparrow$ 
& \textbf{SSIM} $\uparrow$ 
& \textbf{FSIM} $\uparrow$ 
& \textbf{HFEN} $\downarrow$ 
& \textbf{GMSD} $\downarrow$ \\
\midrule
\multirow{2}{*}{AAPM-Mayo}
& ADAPT without GAT & 36.89 & 0.8851 & 0.9390 & 0.2012 & 0.0369 \\
& \textbf{ADAPT with GAT}
& \textbf{37.10}
& \textbf{0.9021}
& \textbf{0.9497}
& \textbf{0.1989}
& \textbf{0.0325} \\
\midrule
\multirow{2}{*}{LIDC-IDRI 12{,}500}
& ADAPT without GAT & 30.27 & 0.7804 & 0.9022 & 0.4301 & 0.0903 \\
& \textbf{ADAPT with GAT}
& \textbf{30.84}
& \textbf{0.7980}
& \textbf{0.9077}
& \textbf{0.4055}
& \textbf{0.0867} \\
\midrule
\multirow{2}{*}{Piglet 5\%}
& ADAPT without GAT & 33.90 & 0.9363 & 0.9406 & 0.4207 & 0.0596 \\
& \textbf{ADAPT with GAT}
& \textbf{34.02}
& \textbf{0.9383}
& \textbf{0.9442}
& \textbf{0.4141}
& \textbf{0.0587} \\
\bottomrule
\end{tabular*}%
}
\caption{Effect of variance stabilization for scratch ADAPT with $N=3$. The no-GAT fit uses the original normalized intensity domain.}
\label{tab:gat_ablation}
\end{table*}
\paragraph{Architecture and optimizer.}
The denoiser is a five-layer residual CNN: a \(3\times3\) input convolution
and three \(3\times3\) hidden convolutions use 64 channels, with hidden
dilations \(1,2,3\), followed by a \(1\times1\) single-channel output
convolution. Leaky-ReLU with slope \(0.2\) follows every non-output
convolution, and the network subtracts the predicted residual from its input.
The deformation predictor is a four-linear-layer coordinate MLP with hidden
dimension \(D=128\) and Leaky-ReLU slope \(0.2\). It receives normalized
in-plane coordinates and \(k/\max_{j\in\mathcal{I}_N}|j|\), and outputs a
two-component pixel-displacement velocity. The final layer is initialized
from \(\mathcal{U}[-10^{-5},10^{-5}]\) with zero bias. Velocities are
integrated with seven scaling-and-squaring steps; image warps use bilinear
interpolation and border padding, while validity masks and transported
innovations use zero padding. These values are fixed
across datasets unless an ablation explicitly varies them. The two blocks use
separate Adam optimizers with \((\beta_1,\beta_2)=(0.9,0.99)\). Both use learning rate
\(5\times10^{-4}\) for AAPM-Mayo and \(10^{-3}\) for LIDC-IDRI and Piglet.
The remaining Adam options use the PyTorch defaults: \(\epsilon=10^{-8}\),
zero weight decay, and AMSGrad disabled. We use neither a learning-rate
scheduler nor gradient clipping. Model optimization and warping use
single-precision tensors; the two-parameter IRLS linear solves use double
precision for the rank and condition-number checks. For each reported seed,
we seed Python, NumPy, and PyTorch on CPU and CUDA, disable cuDNN benchmarking,
enable deterministic cuDNN behavior, and request deterministic PyTorch
algorithms with warnings enabled for operations without a deterministic CUDA
implementation.
The velocity-smoothness weight is \(\lambda_u=0.0025\); the
backward-prediction and consistency weights are
\(\lambda_b=\lambda_c=0.1\).
\paragraph{Resolution and checkpoints.}
Scratch optimization first runs a half-resolution stage with a configured
5,000-update stage cap and a 500-update burn-in. If plateau stopping leaves
part of the shared 2,500-update target horizon, optimization continues at full
resolution with a 2,500-update stage cap and a 100-update burn-in. Thus, the
stage caps never expand the per-target 2,500-update horizon.
Transferred targets use only the full-resolution stage with a 100-update
burn-in. At each adaptive stage, the monitored score is the mean of the latest
100 raw total objectives. An improvement must exceed \(10^{-6}\), and 100
consecutive eligible non-improving state evaluations trigger the end of that
stage. The retained state is the endpoint of the last window that met the improvement criterion,
and its online weights, EMA weights, and Adam moments are restored before a
subsequent resolution stage. In
fixed-budget transfer, burn-in-based stopping and best-checkpoint restoration
are disabled, so \(B\) denotes exactly \(B\) full-resolution updates for each
non-anchor slice. To stabilize cold-start optimization, we maintain the EMA
denoiser and gradually transition registration targets from the raw
observations to detached EMA estimates.

\paragraph{Teacher and valid pixels.}
Let \(z=\mathcal{T}(y)\) denote a transformed observation and \(\bar{G}\) the detached EMA denoiser. During cold-start warm-up, registration uses
\[
\begin{aligned}
q_t&=\operatorname{sg}\!\left[(1-\alpha)z_t+\alpha\bar{G}(z_t)\right],\\
q_{t+k}&=\operatorname{sg}\!\left[(1-\alpha)z_{t+k}
+\alpha\bar{G}(z_{t+k})\right];
\end{aligned}
\]
here \(\operatorname{sg}\) denotes stop-gradient, \(\alpha\) increases linearly
from \(0\) to \(1\) over the first 100 updates of the initial scratch
half-resolution stage, and \(\alpha=1\) in every other stage. If
\(\phi^{(\ell)}\) and \(\bar{\phi}^{(\ell)}\) denote the online and EMA
weights at local state \(\ell\), respectively, then
\[
\begin{aligned}
\bar{\phi}^{(\ell)}
&=\rho_\ell\bar{\phi}^{(\ell-1)}
+(1-\rho_\ell)\phi^{(\ell)},\\
\rho_\ell
&=\min\!\left(0.99,1-\frac{1}{\ell+1}\right).
\end{aligned}
\]
The EMA weights are copied from the online denoiser at the start of every
resolution stage and updated before evaluating that state's objective. For
\[
u_{\theta,k}^{\pm}
=\operatorname{Exp}(\pm v_{\theta,k})-\mathrm{Id},
\]
write \(W_b\) and \(W_0\) for border- and zero-padded pull warps. Let
\(C_k^+\) and \(C_k^-\) be their direction-specific geometric-validity
masks. At the active resolution, the common target foreground is
\(V(p)=\mathbf{1}\{y_t(p)>b\}\), with \(b=0.03\) for AAPM-Mayo and
\(b=0.01\) for LIDC-IDRI and Piglet. The binary registration masks are
\[
H_k^+=V\cap C_k^+,
\qquad
H_k^-=\bigl(W_0(V,u_{\theta,k}^-)>0.5\bigr)\cap C_k^- .
\]
The foreground and geometric masks are intersected separately for each pair
and direction. If an intersection contains fewer than 32 pixels, it is
replaced by that direction's geometry-only mask; a geometry-only mask with
fewer than 32 pixels raises an error instead of producing an empty loss.
For each support, compute the aligned-support-minus-target residual:
\(q_k^+=W_b(q_{t+k},u_{\theta,k}^+)\) and
\(r_k=q_k^+-q_t\). One robust residual scale is pooled across every valid
support pixel in the current local problem:
\begin{equation}
\begin{aligned}
\mathcal{P}&=\{(k,p):H_k^+(p)=1\},\\
m_r&=\underset{(k,p)\in\mathcal{P}}{\operatorname{median}}\,r_k(p),\\
\widehat{\sigma}_r
&=\frac{1}{0.6745}
\underset{(k,p)\in\mathcal{P}}{\operatorname{median}}
\left|r_k(p)-m_r\right|,\qquad \tau=3\widehat{\sigma}_r,\\
\widehat{\Delta A}_k&=\mathcal{S}_{\tau}(r_k),\\
M_k&=H_k^+\odot\operatorname{clip}\!\left[
\exp\!\left(-\frac{|\widehat{\Delta A}_k|}
{s_{\mathrm{GAT}}\gamma}\right),10^{-6},1\right].
\end{aligned}
\label{eq:app_discrepancy_update}
\end{equation}
Here
\(\mathcal{S}_{\tau}(a)=\operatorname{sign}(a)\max(|a|-\tau,0)\),
\(s_{\mathrm{GAT}}=2/\sqrt{K}\), \(\gamma=0.005\), and \(M_k\) is used only
by the denoiser objective. If the pooled MAD is non-finite or no larger than
the numerical tolerance, the recorded fallback is
\(\widehat{\sigma}_r=\tau=0\).
Registration uses the signed innovation, with its inverse warp on the support grid (Eq.~\eqref{eq:loss_reg}); its two valid-pixel masks are binary. During denoising the aligned observation and the weights are detached. The reliability floor prevents a zero denominator on a nonempty mask.

\paragraph{Why soft-threshold?}
For fixed alignment and anatomy in Eq.~\eqref{eq:full_energy}, the residual $r$ gives the subproblem
\[
 \min_d \tfrac12\|r-d\|_2^2+\lambda\|d\|_1 .
\]
The solution is $\operatorname{sign}(r)\max(|r|-\lambda,0)$. ADAPT sets $\lambda$ from the current pooled residual scale. The registration step adds a reverse-direction term; the denoiser replaces direct target self-fidelity by the two cross-slice predictions and their consistency. The soft-thresholding step solves the scalar problem exactly; the two networks each take one optimizer step on their respective losses.

Table~\ref{tab:gat_ablation} compares the default fit with fitting the same architecture without the variance transform.

\begin{table*}[!tp]
\centering
\parbox[t]{\columnwidth}{\vspace{0pt}
\centering
{\small
\setlength{\tabcolsep}{2.3pt}
\begin{tabular*}{\linewidth}{@{\extracolsep{\fill}}lcccc@{}}
\toprule
\textbf{Mode} & \textbf{PSNR}$\uparrow$ & \textbf{SSIM}$\uparrow$ & \textbf{Iters}$\downarrow$ & \textbf{Time (s)}$\downarrow$ \\
\midrule
Scratch & 37.10 & 0.9021 & 1571.5 & 41.70 \\
Registration only & 36.15 & 0.8949 & 715.8 & 26.09 \\
Denoiser only & 37.18 & 0.9079 & 621.8 & 22.65 \\
\midrule
\textbf{Both (Ours)} & \textbf{37.76} & \textbf{0.9094} & \textbf{305.7} & \textbf{11.07} \\
\bottomrule
\end{tabular*}
}
\caption{Weights transferred between AAPM-Mayo slices ($N=3$). Scratch transfers neither network.}
\label{tab:adaptive_transfer_ablation}
}\hfill%
\parbox[t]{\columnwidth}{\vspace{0pt}
\centering
{\small
\setlength{\tabcolsep}{1.1pt}
\begin{tabular*}{\linewidth}{@{\extracolsep{\fill}}ccccc@{}}
\toprule
\(\mathbf{B}\) & \textbf{Time (s)} & \textbf{AAPM} & \textbf{LIDC 12.5K} & \textbf{Piglet 5\%} \\
& & \multicolumn{3}{c}{\textit{PSNR / SSIM}} \\
\midrule
1   & 0.083 & 26.39 / 0.7593 & 24.26 / 0.4929 & 29.02 / 0.7761 \\
2   & 0.095 & 26.45 / 0.7615 & 26.75 / 0.6419 & 29.12 / 0.7782 \\
4   & 0.128 & 31.85 / 0.8266 & 27.51 / 0.6604 & 31.83 / 0.8533 \\
8   & 0.172 & 33.28 / 0.8425 & 29.00 / 0.7084 & 32.76 / 0.8793 \\
16  & 0.228 & 35.83 / 0.8770 & 30.05 / 0.7401 & 33.42 / 0.9118 \\
32  & 0.472 & 36.63 / 0.8931 & 30.48 / 0.7553 & 33.62 / 0.9210 \\
64  & 1.224 & 37.12 / 0.9024 & 30.91 / 0.7734 & 33.85 / 0.9353 \\
128 & 2.415 & 37.69 / 0.9071 & 31.01 / 0.7806 & 33.94 / 0.9379 \\
\bottomrule
\end{tabular*}
}
\caption{Fixed-budget transfer. Entries give three-seed mean PSNR/SSIM; Tables~\ref{tab:seed_stability} and~\ref{tab:lidc_seed_stability} give SDs for the three largest budgets.}
\label{tab:budgeted_full_sweep}
}
\end{table*}

\begin{table*}[!tp]
\centering
{\small\setlength{\tabcolsep}{2pt}
\begin{tabular*}{\linewidth}{@{\extracolsep{\fill}}l|cc|c|cc|cc}
\toprule
\textbf{Method} & \textbf{Time} $\downarrow$ & \textbf{Iters} $\downarrow$ & \textbf{Params} $\downarrow$ & \textbf{PSNR} $\uparrow$ & \textbf{SSIM} $\uparrow$ & \textbf{PSNR SD} $\downarrow$ & \textbf{SSIM SD} $\downarrow$ \\
\midrule
DIP~\citep{Ulyanov_2018_DIP} & 68.74s & 3000 & 2.22M & 35.23 & 0.7895 & 0.1121 & 0.00368 \\
ZS-N2N~\citep{Mansour_2023_ZSN2N} & 9.86s & 3000 & 21.3K & 33.68 & 0.8129 & \textbf{0.0224} & \textbf{0.00072} \\
Noise2Detail~\citep{chobola2025lightweight} & 15.13s & 2000 & 22.0K & 34.11 & 0.8275 & 0.0537 & 0.00127 \\
Filter2Noise~\citep{Sun_2025_Filter2Noise} & 17.22s & 500 & \textbf{3.6K} & 35.36 & 0.8334 & 0.1133 & 0.00316 \\
Deformed2Self~\citep{Xu_2021_Deformed2Self} & 307.58s & 4100 & 2.11M & 35.85 & 0.8662 & 0.1327 & 0.00208 \\
\midrule
\textbf{Ours (Scratch)} & 41.70s & 1571.5 & 145.3K & 37.10 & 0.9021 & 0.1139 & 0.00128 \\
\textbf{Ours + Adaptive Transfer} & 11.07s & 305.7 & 145.3K & \textbf{37.76} & \textbf{0.9094} & 0.0572 & 0.00083 \\
\textbf{Ours + Budgeted Transfer ($B=32$)} & \textbf{0.47s} & \textbf{32} & 145.3K & 36.63 & 0.8931 & 0.1488 & 0.00220 \\
\textbf{Ours + Budgeted Transfer ($B=64$)} & \underline{1.22s} & \underline{64} & 145.3K & 37.12 & 0.9024 & 0.1225 & 0.00189 \\
\textbf{Ours + Budgeted Transfer ($B=128$)} & 2.41s & 128 & 145.3K & \underline{37.69} & \underline{0.9071} & 0.0733 & 0.00095 \\
\bottomrule
\end{tabular*}%
}
\caption{Slice-wise TTO on AAPM-Mayo. Time is measured on one RTX~5090; K and M denote thousands and millions of trainable parameters. SD is the sample standard deviation of the three seed-level dataset averages.}
\label{tab:zero_shot_tto_comparison}
\end{table*}

\section{Checkpoints, transfer and timing}
\label{app:continual_operation}

\subsection{Transfer between slices}
\paragraph{Starting at the central slice.}
We sort each volume by physical $z$ and select the target nearest the midpoint among those with every support in $\mathcal{I}_N$. We fit this anchor once from scratch with adaptive stopping. Independent copies of its selected denoiser and registration weights initialize the two directions. Each chain proceeds outward: Adaptive Transfer passes the selected full-resolution checkpoint to the next slice; Budgeted Transfer passes the weights after exactly $B$ full-resolution updates. Each budget restarts both chains from the same anchor.

\paragraph{Transferred and reinitialized state.}
Continual transfer propagates only the online denoiser and registration
weights. Adam moments are reset for every target slice, and the EMA teacher is
reinitialized from the transferred denoiser. Sparse innovations, reliability
masks, residual statistics, IRLS noise estimates, and generalized Anscombe
parameters are recomputed from the current target and its noisy supports.
These observed slices provide all the image inputs for the new fit.
Table~\ref{tab:adaptive_transfer_ablation} compares which weights initialize the next target. Transferring both improves mean PSNR; transferring registration alone is faster but lowers PSNR relative to scratch.

\paragraph{Fixed update budgets.}
Table~\ref{tab:budgeted_full_sweep} gives the full range of budgets. Quality is averaged first over eligible subsequent targets for each seed and then over seeds. Time equally weights the three dataset means for non-anchor targets. For AAPM-Mayo timings, see Table~\ref{tab:runtime_compact}.

\subsection{Runtime and checkpoint selection}
\paragraph{Including the first fit.}
For a scan with $n$ evaluated targets, let $a$ be the time for its central fit and $b$ the mean time for its other targets. Its total processing cost is $a+(n-1)b$. We sum these costs over scans and divide by the total number of processed targets; the two directions share one central fit per scan.
Budgeted time includes calibration, model construction, weight loading, optimization and inverse transformation. It excludes loading the data, writing images and calculating metrics. In Table~\ref{tab:zero_shot_tto_comparison}, time for transfer refers only to subsequent targets.

\paragraph{Reference for stopping.}
Table~\ref{tab:autostop_regret} compares adaptive stopping with an oracle that selects the checkpoint with the highest clean-target PSNR after optimization. Both checkpoints come from the same target--seed trajectory, so the gap measures the PSNR lost to checkpoint selection within that run.

\begin{table}[!htbp]
\centering
{\small
\setlength{\tabcolsep}{2pt}
\begin{tabular*}{\linewidth}{@{\extracolsep{\fill}}lcc@{}}\toprule
Dataset & Adaptive PSNR & Oracle PSNR\\\midrule
AAPM-Mayo & 37.76 & 37.85\\
LIDC, 12,500 photons & 31.10 & 31.21\\
Piglet, 5\% dose & 34.06 & 34.14\\\bottomrule
\end{tabular*}
}
\caption{Mean PSNR (dB) at the selected and oracle checkpoints.}
\label{tab:autostop_regret}
\end{table}

\begin{table*}[!tp]
\centering
{\small
\setlength{\tabcolsep}{1.5pt}
\begin{tabular}{@{}lccccc@{\hspace{4pt}}ccccc@{}}
\toprule
\multirow{2}{*}{\textbf{Method}} & \multicolumn{5}{c}{\textbf{AAPM-Mayo (Quarter-Dose CT)}} & \multicolumn{5}{c}{\textbf{Piglet (5\% Ultra-Low-Dose CT)}} \\
\cmidrule(lr){2-6} \cmidrule(l){7-11}
 & \textbf{PSNR}$\uparrow$ & \textbf{SSIM}$\uparrow$ & \textbf{FSIM}$\uparrow$ & \textbf{HFEN}$\downarrow$ & \textbf{GMSD}$\downarrow$ & \textbf{PSNR}$\uparrow$ & \textbf{SSIM}$\uparrow$ & \textbf{FSIM}$\uparrow$ & \textbf{HFEN}$\downarrow$ & \textbf{GMSD}$\downarrow$ \\
\midrule
Baseline (Noisy) & 30.30 & 0.7222 & 0.8772 & 0.3363 & 0.0874 & 32.67 & 0.8604 & 0.9237 & 0.4774 & 0.0812 \\
\addlinespace[1pt]\multicolumn{11}{@{}l}{\textit{Supervised References}} \\
RED-CNN~\citep{chen2017low} & 38.35 & 0.9223 & 0.9398 & 0.1744 & 0.0332 & 37.64 & 0.9589 & 0.9587 & 0.2821 & 0.0378 \\
ESAU-Net~\citep{chen2023ascon} & 38.48 & 0.9242 & 0.9393 & 0.1717 & 0.0318 & 38.62 & 0.9641 & 0.9608 & 0.2496 & 0.0338 \\
\addlinespace[1pt]\multicolumn{11}{@{}l}{\textit{Non-learning based}} \\
NLM~\citep{Buades_2005_NLM} & 34.35 & 0.7698 & 0.8734 & 0.3369 & 0.0964 & 33.08 & 0.8876 & 0.9137 & 0.4918 & 0.0783 \\
BM3D~\citep{Dabov_2007_BM3D} & 34.67 & 0.7764 & 0.8547 & 0.3258 & 0.0900 & 33.78 & 0.9270 & 0.9344 & 0.4289 & 0.0640 \\
\addlinespace[1pt]\multicolumn{11}{@{}l}{\textit{Self-Supervised: Noisy-Dataset Based}} \\
Noise2Void~\citep{Krull_2019_N2V} & 32.57 & 0.7786 & 0.8977 & 0.3286 & 0.0739 & 32.60 & 0.8650 & 0.8956 & 0.5187 & 0.0825 \\
NB2NB~\citep{Huang_2021_NB2NB} & 33.21 & 0.7922 & 0.9037 & 0.3187 & 0.0715 & 32.60 & 0.8775 & 0.9036 & 0.5137 & 0.0743 \\
Noise2Info~\citep{wang2023noise2info} & 33.65 & 0.8364 & 0.8981 & 0.3076 & 0.0831 & 32.96 & 0.9167 & 0.8919 & 0.5202 & 0.0822 \\
Noise2Sim~\citep{niu2023noise2sim} & \underline{37.38} & \textbf{0.9155} & 0.9419 & \underline{0.1934} & 0.0359 & \underline{34.04} & 0.9358 & 0.9434 & 0.4174 & \underline{0.0584} \\
GR2R~\citep{monroy2025generalized} & 34.18 & 0.8357 & 0.9220 & 0.2724 & 0.0588 & 32.55 & 0.8559 & 0.8982 & 0.5020 & 0.0785 \\
\addlinespace[1pt]\multicolumn{11}{@{}l}{\textit{Self-Supervised: Zero-shot (Single-slice)}} \\
DIP~\citep{Ulyanov_2018_DIP} & 35.23 & 0.7895 & 0.8804 & 0.2766 & 0.0426 & 33.38 & 0.9328 & 0.9316 & 0.4502 & 0.0647 \\
ZS-N2N~\citep{Mansour_2023_ZSN2N} & 33.68 & 0.8129 & 0.9107 & 0.2911 & 0.0631 & 32.69 & 0.8620 & 0.8931 & 0.5182 & 0.0818 \\
Noise2Detail~\citep{chobola2025lightweight} & 34.11 & 0.8275 & 0.9185 & 0.2724 & 0.0585 & 32.81 & 0.8680 & 0.8976 & 0.5067 & 0.0796 \\
Filter2Noise~\citep{Sun_2025_Filter2Noise} & 35.36 & 0.8334 & 0.9265 & 0.2895 & 0.0625 & 32.94 & 0.8949 & 0.9127 & 0.4951 & 0.0741 \\
\addlinespace[1pt]\multicolumn{11}{@{}l}{\textit{Self-Supervised: Zero-shot (Multi-slice)}} \\
Deformed2Self~\citep{Xu_2021_Deformed2Self} & 35.85 & 0.8662 & 0.9144 & 0.2299 & 0.0377 & 33.42 & 0.9339 & 0.9277 & 0.4478 & 0.0622 \\
NS-N2N~\citep{Zhou_2024_NSN2N} & 35.91 & 0.8584 & 0.9235 & 0.2325 & 0.0396 & 33.85 & 0.9272 & 0.9392 & 0.4283 & 0.0600 \\
\midrule
\textbf{Ours ($N=2$)} & 37.05 & 0.9017 & \underline{0.9496} & 0.1994 & \underline{0.0326} & 33.97 & 0.9372 & 0.9435 & 0.4164 & 0.0592 \\
\textbf{Ours ($N=3$)} & 37.10 & 0.9021 & \textbf{0.9497} & 0.1989 & \textbf{0.0325} & 34.02 & \textbf{0.9383} & \underline{0.9442} & \underline{0.4141} & 0.0587 \\
\textbf{Ours ($N=3$, Adaptive Transfer)} & \textbf{37.76} & \underline{0.9094} & 0.9367 & \textbf{0.1800} & 0.0340 & \textbf{34.06} & \underline{0.9380} & \textbf{0.9443} & \textbf{0.4121} & \textbf{0.0580} \\
\bottomrule
\end{tabular}
}
\caption{Full results for the two conditions in Table~\ref{tab:aapm_piglet_results}. Bold and underline rank clean-target-free methods only.}
\label{tab:aapm_piglet_results_full}
\end{table*}

\FloatBarrier
\section{Full comparisons and uncertainty}
\label{app:aapm_piglet_additional}

Table~\ref{tab:aapm_piglet_results_full} groups the AAPM-Mayo and Piglet results by training setting. Supervised references use clean training targets.
We rank only clean-target-free methods. ESAU-Net is the denoising backbone of ASCON~\citep{chen2023ascon}.

Table~\ref{tab:lidc_noiselevel_results_full} gives the corresponding PSNR and SSIM results for LIDC-IDRI at all three photon counts.

\subsection{Paired comparisons}

\paragraph{Matched targets.}
We compare \(N=3\) Adaptive Transfer with
Deformed2Self~\citep{Xu_2021_Deformed2Self},
Noise2Sim~\citep{niu2023noise2sim}, and
NS-N2N~\citep{Zhou_2024_NSN2N} using the available per-target PSNR and SSIM
values. Table~\ref{tab:paired_ci_aapm_piglet} covers 1,377 matched targets from two held-out AAPM-Mayo volumes and 47 from the single Piglet volume. Table~\ref{tab:paired_ci_lidc} covers 538 matched targets from four LIDC-IDRI patients at 12,500 photons. The LIDC comparison uses Adaptive Transfer; Figure~\ref{fig:lidc_noiselevel_summary} shows scratch fits.

\FloatBarrier
\begin{table*}[!tp]
\centering
{\small\setlength{\tabcolsep}{3pt}
\begin{tabular}{@{}ll|cc|cc|cc@{}}
\toprule
\multirow{2}{*}{\textbf{Method family}} & \multirow{2}{*}{\textbf{Method}} 
& \multicolumn{2}{c|}{\textbf{12,500}} 
& \multicolumn{2}{c|}{\textbf{25,000}} 
& \multicolumn{2}{c}{\textbf{50,000}} \\
\cmidrule(lr){3-4} \cmidrule(lr){5-6} \cmidrule(l){7-8}
& & \textbf{PSNR} $\uparrow$ & \textbf{SSIM} $\uparrow$
& \textbf{PSNR} $\uparrow$ & \textbf{SSIM} $\uparrow$
& \textbf{PSNR} $\uparrow$ & \textbf{SSIM} $\uparrow$ \\
\midrule
& Baseline (Noisy) & 25.61 & 0.5030 & 28.22 & 0.5988 & 30.75 & 0.6923 \\
\midrule
\multirow{2}{*}{Supervised references} & RED-CNN~\citep{chen2017low} & 35.76 & 0.9185 & 36.89 & 0.9340 & 37.77 & 0.9445 \\
& ESAU-Net~\citep{chen2023ascon} & 36.06 & 0.9214 & 37.21 & 0.9393 & 38.29 & 0.9474 \\
\midrule
\multirow{2}{*}{Non-learning based} & NLM~\citep{Buades_2005_NLM} & 26.95 & 0.6823 & 30.41 & 0.7787 & 31.94 & 0.8327 \\
& BM3D~\citep{Dabov_2007_BM3D} & 27.00 & 0.6717 & 30.49 & 0.7769 & 32.52 & 0.8426 \\
\midrule
\multirow{5}{*}{\shortstack[l]{Self-supervised:\\noisy-dataset based}} & Noise2Void~\citep{Krull_2019_N2V} & 24.84 & 0.5156 & 27.30 & 0.6061 & 29.13 & 0.5932 \\
& NB2NB~\citep{Huang_2021_NB2NB} & 27.61 & 0.6201 & 29.49 & 0.6979 & 31.14 & 0.7674 \\
& Noise2Info~\citep{wang2023noise2info} & 27.72 & 0.6303 & 29.89 & 0.7186 & 32.47 & 0.8314 \\
& Noise2Sim~\citep{niu2023noise2sim} & 30.61 & \textbf{0.8686} & 31.18 & \textbf{0.8781} & 32.16 & \textbf{0.8871} \\
& GR2R~\citep{monroy2025generalized} & 24.87 & 0.5077 & 27.32 & 0.5983 & 29.32 & 0.6807 \\
\midrule
\multirow{4}{*}{\shortstack[l]{Zero-shot:\\single-slice}} & DIP~\citep{Ulyanov_2018_DIP} & 23.57 & 0.4875 & 26.77 & 0.6021 & 29.80 & 0.7230 \\
& ZS-N2N~\citep{Mansour_2023_ZSN2N} & 26.53 & 0.5858 & 28.37 & 0.6549 & 29.94 & 0.7176 \\
& Noise2Detail~\citep{chobola2025lightweight} & 26.96 & 0.6104 & 29.01 & 0.6914 & 32.00 & 0.8137 \\
& Filter2Noise~\citep{Sun_2025_Filter2Noise} & 29.98 & 0.7781 & 31.15 & 0.8201 & 31.25 & 0.8567 \\
\midrule
\multirow{2}{*}{\shortstack[l]{Zero-shot:\\multi-slice}} & Deformed2Self~\citep{Xu_2021_Deformed2Self} & 30.19 & 0.7345 & 31.74 & 0.8127 & 32.33 & 0.8678 \\
& NS-N2N~\citep{Zhou_2024_NSN2N} & 30.41 & 0.7650 & 31.75 & 0.8335 & 33.27 & 0.8682 \\
\midrule
& \textbf{Ours ($N=2$)} & 30.47 & 0.7884 & 31.98 & 0.8314 & 33.08 & 0.8629 \\
& \textbf{Ours ($N=3$)} & \underline{30.84} & \underline{0.7980} & \underline{32.35} & \underline{0.8364} & \textbf{33.53} & \underline{0.8724} \\
& \textbf{Ours ($N=3$, Adaptive Transfer)} & \textbf{31.10} & 0.7747 & \textbf{32.47} & 0.8285 & \underline{33.33} & 0.8656 \\
\bottomrule
\end{tabular}%
}
\caption{LIDC-IDRI by photon count. Figure~\ref{fig:lidc_noiselevel_summary} plots the scratch $N=3$ curve; the transfer row is a separate operating mode. Supervised methods are excluded from the ranking.}
\label{tab:lidc_noiselevel_results_full}
\end{table*}

\begin{table*}[!tp]
\centering
{\small
\setlength{\tabcolsep}{4pt}
\begin{tabular*}{\linewidth}{@{\extracolsep{\fill}}lllcllll@{}}
\toprule
\textbf{Dataset} & \textbf{Baseline} & \textbf{Metric} &
\(\boldsymbol{n}\) & \(\boldsymbol{\Delta}\) &
\textbf{95\% CI} & \(\boldsymbol{p_{\mathrm{Holm}}}\) &
\textbf{Decision} \\
\midrule
\multirow{6}{*}{AAPM}
& \multirow{2}{*}{Deformed2Self} & PSNR & 1377 & 1.91 & [1.869, 1.952] & \(<0.001\) & ADAPT advantage \\
& & SSIM & 1377 & 0.0432 & [0.0428, 0.0436] & \(<0.001\) & ADAPT advantage \\
\cmidrule(lr){2-8}
& \multirow{2}{*}{NS-N2N} & PSNR & 1377 & 1.85 & [1.819, 1.882] & \(<0.001\) & ADAPT advantage \\
& & SSIM & 1377 & 0.0510 & [0.0507, 0.0513] & \(<0.001\) & ADAPT advantage \\
\cmidrule(lr){2-8}
& \multirow{2}{*}{Noise2Sim} & PSNR & 1377 & 0.38 & [0.341, 0.416] & \(<0.001\) & ADAPT advantage \\
& & SSIM & 1377 & -0.0061 & [-0.0064, -0.0058] & \(<0.001\) & Baseline advantage \\
\midrule
\multirow{6}{*}{Piglet 5\%}
& \multirow{2}{*}{Deformed2Self} & PSNR & 47 & 0.64 & [0.579, 0.753] & \(<0.001\) & ADAPT advantage \\
& & SSIM & 47 & 0.0041 & [0.0038, 0.0045] & \(<0.001\) & ADAPT advantage \\
\cmidrule(lr){2-8}
& \multirow{2}{*}{NS-N2N} & PSNR & 47 & 0.21 & [0.149, 0.256] & \(<0.001\) & ADAPT advantage \\
& & SSIM & 47 & 0.0108 & [0.0105, 0.0109] & \(<0.001\) & ADAPT advantage \\
\cmidrule(lr){2-8}
& \multirow{2}{*}{Noise2Sim} & PSNR & 47 & 0.02 & [-0.029, 0.070] & 0.443 & Unresolved \\
& & SSIM & 47 & 0.0022 & [0.0018, 0.0026] & \(<0.001\) & ADAPT advantage \\
\bottomrule
\end{tabular*}
}
\caption{Paired uncertainty analysis for \(N=3\) Adaptive Transfer against
Deformed2Self, Noise2Sim, and NS-N2N on AAPM-Mayo quarter-dose and Piglet
5\%. Positive \(\Delta\) favors ADAPT. Intervals are unadjusted conditional
95\% moving-block-bootstrap CIs with a primary span of 10 evaluated targets;
\(p_{\mathrm{Holm}}\) uses the prespecified 18-test family.}
\label{tab:paired_ci_aapm_piglet}
\end{table*}

\begin{table*}[!tp]
\centering
{\small
\setlength{\tabcolsep}{4pt}
\begin{tabular*}{\linewidth}{@{\extracolsep{\fill}}cllcllll@{}}
\toprule
\textbf{Photons} & \textbf{Baseline} & \textbf{Metric} &
\(\boldsymbol{n}\) & \(\boldsymbol{\Delta}\) &
\textbf{95\% CI} & \(\boldsymbol{p_{\mathrm{Holm}}}\) &
\textbf{Decision} \\
\midrule
\multirow{6}{*}{12{,}500}
& \multirow{2}{*}{Deformed2Self} & PSNR & 538 & 0.91 & [0.858, 0.949] & \(<0.001\) & ADAPT advantage \\
& & SSIM & 538 & 0.0402 & [0.0392, 0.0411] & \(<0.001\) & ADAPT advantage \\
\cmidrule(lr){2-8}
& \multirow{2}{*}{NS-N2N} & PSNR & 538 & 0.69 & [0.644, 0.739] & \(<0.001\) & ADAPT advantage \\
& & SSIM & 538 & 0.0097 & [0.0089, 0.0107] & \(<0.001\) & ADAPT advantage \\
\cmidrule(lr){2-8}
& \multirow{2}{*}{Noise2Sim} & PSNR & 538 & 0.49 & [0.451, 0.546] & \(<0.001\) & ADAPT advantage \\
& & SSIM & 538 & -0.0939 & [-0.0948, -0.0930] & \(<0.001\) & Baseline advantage \\
\bottomrule
\end{tabular*}
}
\caption{Paired uncertainty analysis for \(N=3\) Adaptive Transfer against
Deformed2Self, Noise2Sim, and NS-N2N on LIDC-IDRI at 12{,}500 photons.
Positive \(\Delta\) favors ADAPT. Intervals are unadjusted conditional 95\%
CIs from the primary 10-target moving-block bootstrap;
\(p_{\mathrm{Holm}}\) uses the prespecified 18-test family.}
\label{tab:paired_ci_lidc}
\end{table*}

\begin{table*}[!t]
\centering
\begingroup\renewcommand{\arraystretch}{1.25}\small\setlength{\tabcolsep}{1pt}
\parbox[t]{.705\linewidth}{\centering\vspace{0pt}
\begin{tabular*}{\linewidth}{@{\extracolsep{\fill}}lrrrr@{}}
\toprule
\multirow{2}{*}{\textbf{Method}}
& \multicolumn{2}{c}{\textbf{AAPM-Mayo}}
& \multicolumn{2}{c}{\textbf{Piglet 5\%}} \\
\cmidrule(lr){2-3}
\cmidrule(lr){4-5}
& \textbf{PSNR} $\uparrow$
& \textbf{SSIM} $\uparrow$
& \textbf{PSNR} $\uparrow$
& \textbf{SSIM} $\uparrow$ \\
\midrule

DIP
& 35.23\,\ensuremath{\pm}\,0.1121
& 0.7895\,\ensuremath{\pm}\,0.00368
& 33.38\,\ensuremath{\pm}\,0.0374
& 0.9328\,\ensuremath{\pm}\,0.00042 \\

ZS-N2N
& 33.68\,\ensuremath{\pm}\,0.0224
& 0.8129\,\ensuremath{\pm}\,0.00072
& 32.69\,\ensuremath{\pm}\,0.0424
& 0.8620\,\ensuremath{\pm}\,0.00041 \\

Noise2Detail
& 34.11\,\ensuremath{\pm}\,0.0537
& 0.8275\,\ensuremath{\pm}\,0.00127
& 32.81\,\ensuremath{\pm}\,0.0568
& 0.8680\,\ensuremath{\pm}\,0.00087 \\

Filter2Noise
& 35.36\,\ensuremath{\pm}\,0.1133
& 0.8334\,\ensuremath{\pm}\,0.00316
& 32.94\,\ensuremath{\pm}\,0.0587
& 0.8949\,\ensuremath{\pm}\,0.00113 \\

Noise2Sim
& 37.38\,\ensuremath{\pm}\,0.0549
& 0.9155\,\ensuremath{\pm}\,0.00055
& 34.04\,\ensuremath{\pm}\,0.0690
& 0.9358\,\ensuremath{\pm}\,0.00132 \\

Deformed2Self
& 35.85\,\ensuremath{\pm}\,0.1327
& 0.8662\,\ensuremath{\pm}\,0.00208
& 33.42\,\ensuremath{\pm}\,0.0702
& 0.9339\,\ensuremath{\pm}\,0.00141 \\

NS-N2N
& 35.91\,\ensuremath{\pm}\,0.0699
& 0.8584\,\ensuremath{\pm}\,0.00076
& 33.85\,\ensuremath{\pm}\,0.0449
& 0.9272\,\ensuremath{\pm}\,0.00087 \\

\midrule

\textbf{Scratch}
& 37.10\,\ensuremath{\pm}\,0.1139
& 0.9021\,\ensuremath{\pm}\,0.00128
& 34.02\,\ensuremath{\pm}\,0.0574
& 0.9383\,\ensuremath{\pm}\,0.00123 \\

\textbf{Adaptive Transfer}
& 37.76\,\ensuremath{\pm}\,0.0572
& 0.9094\,\ensuremath{\pm}\,0.00083
& 34.06\,\ensuremath{\pm}\,0.0231
& 0.9380\,\ensuremath{\pm}\,0.00086 \\

\textbf{Budgeted ($B=32$)}
& 36.63\,\ensuremath{\pm}\,0.1488
& 0.8931\,\ensuremath{\pm}\,0.00220
& 33.62\,\ensuremath{\pm}\,0.0941
& 0.9210\,\ensuremath{\pm}\,0.00173 \\

\textbf{Budgeted ($B=64$)}
& 37.12\,\ensuremath{\pm}\,0.1225
& 0.9024\,\ensuremath{\pm}\,0.00189
& 33.85\,\ensuremath{\pm}\,0.0798
& 0.9353\,\ensuremath{\pm}\,0.00120 \\

\textbf{Budgeted ($B=128$)}
& 37.69\,\ensuremath{\pm}\,0.0733
& 0.9071\,\ensuremath{\pm}\,0.00095
& 33.94\,\ensuremath{\pm}\,0.0585
& 0.9379\,\ensuremath{\pm}\,0.00053 \\

\bottomrule
\end{tabular*}
\caption{AAPM-Mayo and Piglet 5\%. Entries are the mean $\pm$ sample SD of three seed averages; PSNR is in dB.}
\label{tab:seed_stability}
}\hfill%
\parbox[t]{.28\linewidth}{\centering\vspace{0pt}
\begin{tabular*}{\linewidth}{@{\extracolsep{\fill}}rr@{}}
\toprule
\multicolumn{2}{c}{\textbf{LIDC-IDRI 12,500}} \\
\cmidrule(lr){1-2}
\textbf{PSNR} $\uparrow$
& \textbf{SSIM} $\uparrow$ \\
\midrule

23.57\,\ensuremath{\pm}\,0.1416
& 0.4875\,\ensuremath{\pm}\,0.00489 \\

26.53\,\ensuremath{\pm}\,0.0985
& 0.5858\,\ensuremath{\pm}\,0.00262 \\

26.96\,\ensuremath{\pm}\,0.1058
& 0.6104\,\ensuremath{\pm}\,0.00622 \\

29.98\,\ensuremath{\pm}\,0.1778
& 0.7781\,\ensuremath{\pm}\,0.01681 \\

30.61\,\ensuremath{\pm}\,0.1675
& 0.8686\,\ensuremath{\pm}\,0.00332 \\

30.19\,\ensuremath{\pm}\,0.1312
& 0.7345\,\ensuremath{\pm}\,0.00722 \\

30.41\,\ensuremath{\pm}\,0.0735
& 0.7650\,\ensuremath{\pm}\,0.00102 \\

\midrule

30.84\,\ensuremath{\pm}\,0.1395
& 0.7980\,\ensuremath{\pm}\,0.01622 \\

31.10\,\ensuremath{\pm}\,0.0976
& 0.7747\,\ensuremath{\pm}\,0.01057 \\

30.48\,\ensuremath{\pm}\,0.1304
& 0.7553\,\ensuremath{\pm}\,0.01813 \\

30.91\,\ensuremath{\pm}\,0.1034
& 0.7734\,\ensuremath{\pm}\,0.01318 \\

31.01\,\ensuremath{\pm}\,0.0920
& 0.7806\,\ensuremath{\pm}\,0.00745 \\

\bottomrule
\end{tabular*}
\caption{LIDC-IDRI at 12,500 photons, in the same row order as Table~\ref{tab:seed_stability}.}
\label{tab:lidc_seed_stability}
}
\endgroup
\par\medskip
\centering
{\small
\setlength{\tabcolsep}{3.0pt}
\begin{tabular*}{\linewidth}{@{\extracolsep{\fill}}lcccccc@{}}
\toprule
\multirow{2}{*}{\textbf{Variant}}
& \multicolumn{2}{c}{\textbf{AAPM-Mayo}}
& \multicolumn{2}{c}{\textbf{Piglet 5\%}}
& \multicolumn{2}{c}{\textbf{LIDC-IDRI}} \\
\cmidrule(lr){2-3} \cmidrule(lr){4-5} \cmidrule(l){6-7}
& \textbf{PSNR}$\uparrow$ & \textbf{SSIM}$\uparrow$
& \textbf{PSNR}$\uparrow$ & \textbf{SSIM}$\uparrow$
& \textbf{PSNR}$\uparrow$ & \textbf{SSIM}$\uparrow$ \\
\midrule
Neighbor-only TTO
& 36.34 {\small(-0.76)} & 0.8933 {\small(-0.0088)}
& 33.75 {\small(-0.28)} & 0.9205 {\small(-0.0178)}
& 28.23 {\small(-2.61)} & 0.5946 {\small(-0.2035)} \\
Registration-only Alignment
& 35.59 {\small(-1.51)} & 0.8651 {\small(-0.0370)}
& 33.54 {\small(-0.48)} & 0.9055 {\small(-0.0328)}
& 27.77 {\small(-3.07)} & 0.6058 {\small(-0.1922)} \\
No $\Delta A$
& 36.67 {\small(-0.43)} & 0.8979 {\small(-0.0042)}
& 33.93 {\small(-0.09)} & 0.9296 {\small(-0.0087)}
& 29.62 {\small(-1.22)} & 0.6330 {\small(-0.1651)} \\
Hard Mask instead of $\Delta A$
& 36.84 {\small(-0.26)} & 0.8959 {\small(-0.0062)}
& 33.80 {\small(-0.22)} & 0.9263 {\small(-0.0120)}
& 29.98 {\small(-0.86)} & 0.6350 {\small(-0.1630)} \\
Sequential Reg$\to$Denoise
& 36.89 {\small(-0.21)} & 0.8977 {\small(-0.0044)}
& 33.78 {\small(-0.24)} & 0.9201 {\small(-0.0182)}
& 29.82 {\small(-1.02)} & 0.6557 {\small(-0.1423)} \\
\midrule
\textbf{ADAPT (default)}
& \textbf{37.10} & \textbf{0.9021}
& \textbf{34.02} & \textbf{0.9383}
& \textbf{30.84} & \textbf{0.7980} \\
\bottomrule
\end{tabular*}
}
\caption{Full mechanism ablations for ADAPT. All variants use the scratch $N=3$ setting and are evaluated on AAPM-Mayo~\citep{McCollough_2017_AAPM} quarter-dose, Piglet~\citep{yi2018sharpness} 5\%, and LIDC-IDRI~\citep{Armato_2011_LIDC} at 12{,}500 photons. Numbers in parentheses denote drops relative to default ADAPT, computed from the unrounded means before display rounding.}
\label{tab:mechanism_ablation_full}
\end{table*}

\paragraph{Paired difference.}
For each method, we first average a target's metric over seeds
\(\{42,1234,2026\}\), then pair ADAPT and the baseline by volume and
target-slice identifier. For metric \(m\), target \(i\), and baseline \(b\),
the oriented difference is
\begin{equation}
d_{i,m,b}=\bar m_{i,\mathrm{ADAPT}}-\bar m_{i,b},
\label{eq:paired_ci_difference}
\end{equation}
so positive values favor ADAPT for both metrics. The reported effect is the
slice-pooled mean of these paired differences.

\paragraph{Uncertainty.}
To retain within-volume dependence, we use a volume-stratified moving-block
bootstrap over targets ordered by slice index. The primary span is 10
evaluated targets, with \(L_v=\min\{n_v,10\}\) in volume \(v\).
Overlapping blocks are sampled with replacement within each volume until its
original target count is recovered; volume sizes and slice-pooled weighting
are retained. We use 20,000 replicates and master seed 2027. The 95\% CI is
the 2.5th--97.5th percentile interval of the uncentered bootstrap effects,
and the two-sided \(p\)-value is obtained from the same procedure after
centering each paired-difference series at its observed mean. The displayed
\(p_{\mathrm{Holm}}\) values use the prespecified family of 18
dataset--baseline--metric tests. Repeating the analysis with 5- and
20-target blocks gives the dependence sensitivity check.
The intervals are conditional on the included volumes; for Piglet they describe variation within one animal. Both tables report effects in either direction, including the SSIM comparisons that favor Noise2Sim.

\FloatBarrier
\subsection{Variation across seeds}

For each seed ($42$, $1234$, $2026$), we average each metric over held-out targets. Tables~\ref{tab:seed_stability} and~\ref{tab:lidc_seed_stability} report the mean and sample standard deviation ($\mathrm{ddof}=1$) of the three averages.
All ADAPT rows use $N=3$. Transfer excludes the central target, and each budget starts independent chains from the same anchor. The paired intervals above quantify variation across target blocks.

\section{Mechanism controls and nodule evaluation}
\label{app:mechanism_ablation_details}

\paragraph{Mechanism ablations.}
Table~\ref{tab:mechanism_ablation_full} uses scratch fitting with two neighbors. Neighbor-only removes both deformation and innovation. Registration-only instead aligns the noisy slices and aggregates them without training a denoiser. No innovation retains both networks but disables the signed correction and the reliability weighting. Hard masking replaces both roles with binary rejection of large residuals. Sequential fits registration first and holds the field fixed while fitting the denoiser.

\paragraph{Error at the last annotated section.}
Table~\ref{tab:nodule} in the main paper uses a different protocol: one target, one adjacent support and no transfer. For each evaluated target we compare the restored normalized intensity with the reference inside the target nodule contour. The next slice in physical order has no contour for that nodule. The two single-role controls retain both networks but use the innovation only to correct registration or only to weight denoising. With the warp fixed to the identity, correction and weighting still operate at the original pixel locations.

Only the noisy images enter the fit. We use the contours and reference images afterward to calculate MAE.
\end{document}